\documentclass[letterpaper]{article}
\PassOptionsToPackage{table}{xcolor}
\usepackage{aaai2027}
\usepackage[hyphens]{url}
\usepackage{graphicx}
\usepackage{adjustbox}
\usepackage{natbib}
\usepackage{caption}
\usepackage{booktabs}
\usepackage{multirow}
\usepackage{amsmath}
\usepackage{amssymb}
\usepackage{xcolor}
\newcommand{\tealresource}[1]{\mbox{\pdfstartlink attr{/Border [0 0 0]} user{/Subtype /Link /A << /S /URI /URI (https://#1) >>}\textsf{#1}\pdfendlink}}
\newcommand{\method}{TEAL}
\definecolor{methodrow}{RGB}{232,246,242}
\definecolor{referencerow}{RGB}{244,244,244}
\definecolor{diagnosticrow}{RGB}{238,244,251}
\definecolor{headerrow}{RGB}{232,236,241}
\definecolor{rulegray}{RGB}{112,122,132}
\definecolor{bestgreen}{RGB}{0,104,78}
\definecolor{secondblue}{RGB}{38,86,145}
\newcommand{\best}[1]{\textbf{\textcolor{bestgreen}{#1}}}
\newcommand{\second}[1]{\textbf{\textcolor{secondblue}{#1}}}
\newcommand{\shadebest}[1]{\cellcolor{methodrow}\best{#1}}
\newcommand{\shadesecond}[1]{\cellcolor{diagnosticrow}\second{#1}}
\newcommand{\shadediag}[1]{\cellcolor{diagnosticrow}\textbf{#1}}
\newcommand{\rowref}{\rowcolor{referencerow}}
\newcommand{\rowmethod}{\rowcolor{methodrow}}
\newcommand{\rowdiag}{\rowcolor{diagnosticrow}}
\arrayrulecolor{rulegray}
\newcommand{\IemocapMlpBaselineAcc}{65.68$\pm$2.43}
\newcommand{\IemocapMlpBaselineFOne}{64.32$\pm$1.89}

\newcommand{\IemocapTunedMlpAcc}{66.49$\pm$1.25}
\newcommand{\IemocapTunedMlpFOne}{65.40$\pm$0.92}

\newcommand{\IemocapGatedFusionAcc}{64.75$\pm$1.49}
\newcommand{\IemocapGatedFusionFOne}{63.90$\pm$1.31}

\newcommand{\IemocapTfnLiteAcc}{65.00$\pm$1.98}
\newcommand{\IemocapTfnLiteFOne}{63.75$\pm$1.74}

\newcommand{\IemocapThreeTokenTransformerAcc}{64.56$\pm$1.66}
\newcommand{\IemocapThreeTokenTransformerFOne}{63.78$\pm$1.48}

\newcommand{\IemocapLearnedQueryBridgeAcc}{64.38$\pm$1.18}
\newcommand{\IemocapLearnedQueryBridgeFOne}{62.83$\pm$1.36}

\newcommand{\IemocapTealThreeBKFourAcc}{59.68$\pm$3.32}
\newcommand{\IemocapTealThreeBKFourFOne}{58.83$\pm$3.13}

\newcommand{\IemocapTealThreeBKFourNoGatesAcc}{63.32$\pm$1.13}
\newcommand{\IemocapTealThreeBKFourNoGatesFOne}{61.95$\pm$1.18}

\newcommand{\IemocapTealThreeBKFourMissingTokensAcc}{62.36$\pm$1.37}
\newcommand{\IemocapTealThreeBKFourMissingTokensFOne}{61.46$\pm$1.66}

\newcommand{\IemocapTealThreeBKFourMissingTokensLoraAcc}{61.54$\pm$0.90}
\newcommand{\IemocapTealThreeBKFourMissingTokensLoraFOne}{60.76$\pm$0.46}

\newcommand{\IemocapTealSevenBKFourMissingTokensAcc}{62.27$\pm$1.30}
\newcommand{\IemocapTealSevenBKFourMissingTokensFOne}{61.22$\pm$0.94}

\newcommand{\IemocapTealSevenBKFourMissingTokensLoraAcc}{62.65$\pm$0.39}
\newcommand{\IemocapTealSevenBKFourMissingTokensLoraFOne}{61.66$\pm$0.40}

\newcommand{\IemocapTealSevenBLoraNativeRmsAcc}{63.87$\pm$0.97}
\newcommand{\IemocapTealSevenBLoraNativeRmsFOne}{62.09$\pm$0.52}

\newcommand{\IemocapTealThirtyBKFourMissingTokensAcc}{62.91$\pm$0.63}
\newcommand{\IemocapTealThirtyBKFourMissingTokensFOne}{61.76$\pm$0.28}

\newcommand{\IemocapTealThirtyBKFourMissingTokensLoraAcc}{63.24$\pm$1.31}
\newcommand{\IemocapTealThirtyBKFourMissingTokensLoraFOne}{61.67$\pm$0.85}

\newcommand{\IemocapTealThirtyBFrozenKFiveAcc}{65.40$\pm$2.01}
\newcommand{\IemocapTealThirtyBFrozenKFiveFOne}{63.77$\pm$1.78}

\newcommand{\IemocapTealThirtyBKFiveExpansionLoraAcc}{65.98$\pm$2.09}
\newcommand{\IemocapTealThirtyBKFiveExpansionLoraFOne}{65.03$\pm$2.12}

\newcommand{\IemocapTealThirtyBNativeRmsAcc}{63.07$\pm$0.79}
\newcommand{\IemocapTealThirtyBNativeRmsFOne}{61.59$\pm$0.48}

\newcommand{\IemocapTealThirtyBLoraNativeRmsAcc}{61.99$\pm$2.17}
\newcommand{\IemocapTealThirtyBLoraNativeRmsFOne}{61.20$\pm$1.77}

\newcommand{\IemocapTealThreeBNativeRmsAcc}{64.56$\pm$1.98}
\newcommand{\IemocapTealThreeBNativeRmsFOne}{63.31$\pm$1.39}

\newcommand{\IemocapTealThreeBAnchorNativeRmsAcc}{64.52$\pm$2.05}
\newcommand{\IemocapTealThreeBAnchorNativeRmsFOne}{63.00$\pm$1.93}

\newcommand{\IemocapTealThreeBLoraNativeRmsAcc}{63.10$\pm$1.40}
\newcommand{\IemocapTealThreeBLoraNativeRmsFOne}{61.93$\pm$1.38}

\newcommand{\IemocapLlavaTealKFourNativeRmsAcc}{63.65$\pm$2.03}
\newcommand{\IemocapLlavaTealKFourNativeRmsFOne}{62.41$\pm$1.52}

\newcommand{\IemocapLlavaTealKFourNativeRmsLoraAcc}{63.34$\pm$2.17}
\newcommand{\IemocapLlavaTealKFourNativeRmsLoraFOne}{62.19$\pm$2.16}

\newcommand{\IemocapLlamaThreeTwoVisionKOneNativeRmsAcc}{64.45$\pm$1.59}
\newcommand{\IemocapLlamaThreeTwoVisionKOneNativeRmsFOne}{63.16$\pm$1.59}

\newcommand{\IemocapLlamaThreeTwoVisionTealKFourNativeRmsAcc}{61.40$\pm$0.90}
\newcommand{\IemocapLlamaThreeTwoVisionTealKFourNativeRmsFOne}{59.94$\pm$0.76}

\newcommand{\MoseiMlpAllModalitiesFOne}{78.04$\pm$0.32}
\newcommand{\MoseiMlpAllModalitiesMae}{0.6417$\pm$0.0015}
\newcommand{\MoseiMlpAllModalitiesCorr}{0.6374$\pm$0.0026}
\newcommand{\MoseiMlpAllModalitiesAccTwo}{79.91$\pm$0.36}

\newcommand{\MoseiMlpTextOnlyFOne}{78.17$\pm$0.45}
\newcommand{\MoseiMlpTextOnlyMae}{0.6358$\pm$0.0039}
\newcommand{\MoseiMlpTextOnlyCorr}{0.6448$\pm$0.0071}
\newcommand{\MoseiMlpTextOnlyAccTwo}{80.18$\pm$0.37}

\newcommand{\MoseiLlamaThreeTwoVisionKOneFOne}{77.53$\pm$0.41}
\newcommand{\MoseiLlamaThreeTwoVisionKOneMae}{0.6538$\pm$0.0065}
\newcommand{\MoseiLlamaThreeTwoVisionKOneCorr}{0.6352$\pm$0.0017}
\newcommand{\MoseiLlamaThreeTwoVisionKOneAccTwo}{79.49$\pm$0.52}

\newcommand{\MoseiLlamaThreeTwoVisionKOneNativeRmsFOne}{75.64$\pm$0.82}
\newcommand{\MoseiLlamaThreeTwoVisionKOneNativeRmsMae}{0.6551$\pm$0.0048}
\newcommand{\MoseiLlamaThreeTwoVisionKOneNativeRmsCorr}{0.6096$\pm$0.0061}
\newcommand{\MoseiLlamaThreeTwoVisionKOneNativeRmsAccTwo}{77.67$\pm$0.89}

\newcommand{\MoseiLlamaThreeTwoVisionTealKFourNativeRmsFOne}{74.64$\pm$0.83}
\newcommand{\MoseiLlamaThreeTwoVisionTealKFourNativeRmsMae}{0.6677$\pm$0.0049}
\newcommand{\MoseiLlamaThreeTwoVisionTealKFourNativeRmsCorr}{0.5961$\pm$0.0129}
\newcommand{\MoseiLlamaThreeTwoVisionTealKFourNativeRmsAccTwo}{77.48$\pm$0.53}

\newcommand{\IemocapFeatureShuffleMlpAllAcc}{66.14$\pm$1.29}
\newcommand{\IemocapFeatureShuffleMlpAllFOne}{65.03$\pm$0.96}

\newcommand{\IemocapFeatureShuffleMlpShuffleTextAcc}{32.21$\pm$3.34}
\newcommand{\IemocapFeatureShuffleMlpShuffleTextFOne}{31.13$\pm$2.86}

\newcommand{\IemocapFeatureShuffleMlpShuffleAudioAcc}{50.49$\pm$1.28}
\newcommand{\IemocapFeatureShuffleMlpShuffleAudioFOne}{48.94$\pm$0.87}

\newcommand{\IemocapFeatureShuffleMlpShuffleVisualAcc}{63.20$\pm$1.37}
\newcommand{\IemocapFeatureShuffleMlpShuffleVisualFOne}{61.54$\pm$1.18}

\newcommand{\IemocapFeatureShuffleMlpShuffleEachAcc}{18.70$\pm$1.76}
\newcommand{\IemocapFeatureShuffleMlpShuffleEachFOne}{16.52$\pm$0.70}

\newcommand{\MoseiFeatureShuffleMoseiMlpAllFOne}{78.41$\pm$0.64}

\newcommand{\MoseiFeatureShuffleMoseiMlpAllAccTwo}{80.13$\pm$0.65}

\newcommand{\MoseiFeatureShuffleMoseiMlpShuffleTextFOne}{50.72$\pm$0.38}

\newcommand{\MoseiFeatureShuffleMoseiMlpShuffleTextAccTwo}{54.96$\pm$0.54}

\newcommand{\MoseiFeatureShuffleMoseiMlpShuffleAudioFOne}{78.53$\pm$0.71}

\newcommand{\MoseiFeatureShuffleMoseiMlpShuffleAudioAccTwo}{80.26$\pm$0.72}

\newcommand{\MoseiFeatureShuffleMoseiMlpShuffleVisualFOne}{78.01$\pm$0.61}

\newcommand{\MoseiFeatureShuffleMoseiMlpShuffleVisualAccTwo}{79.76$\pm$0.66}

\newcommand{\MoseiFeatureShuffleMoseiMlpShuffleEachFOne}{50.05$\pm$0.34}

\newcommand{\MoseiFeatureShuffleMoseiMlpShuffleEachAccTwo}{54.39$\pm$0.59}

\newcommand{\MoseiGatedFusionFOne}{78.08$\pm$0.38}
\newcommand{\MoseiGatedFusionMae}{0.6376$\pm$0.0019}
\newcommand{\MoseiGatedFusionCorr}{0.6430$\pm$0.0032}
\newcommand{\MoseiGatedFusionAccTwo}{80.05$\pm$0.39}

\newcommand{\MoseiTfnLiteFOne}{77.75$\pm$0.41}
\newcommand{\MoseiTfnLiteMae}{0.6253$\pm$0.0025}
\newcommand{\MoseiTfnLiteCorr}{0.6472$\pm$0.0020}
\newcommand{\MoseiTfnLiteAccTwo}{79.62$\pm$0.64}

\newcommand{\MoseiThreeTokenTransformerFOne}{77.89$\pm$0.03}
\newcommand{\MoseiThreeTokenTransformerMae}{0.6379$\pm$0.0042}
\newcommand{\MoseiThreeTokenTransformerCorr}{0.6374$\pm$0.0096}
\newcommand{\MoseiThreeTokenTransformerAccTwo}{79.96$\pm$0.20}

\newcommand{\MoseiLearnedQueryBridgeFOne}{76.97$\pm$0.68}
\newcommand{\MoseiLearnedQueryBridgeMae}{0.6319$\pm$0.0033}
\newcommand{\MoseiLearnedQueryBridgeCorr}{0.6355$\pm$0.0043}
\newcommand{\MoseiLearnedQueryBridgeAccTwo}{79.44$\pm$0.58}

\newcommand{\MoseiTealMoseiThreeBFrozenKOneFOne}{77.00$\pm$0.35}
\newcommand{\MoseiTealMoseiThreeBFrozenKOneMae}{0.6376$\pm$0.0045}
\newcommand{\MoseiTealMoseiThreeBFrozenKOneCorr}{0.6291$\pm$0.0015}
\newcommand{\MoseiTealMoseiThreeBFrozenKOneAccTwo}{79.20$\pm$0.38}

\newcommand{\MoseiTealMoseiThreeBLoraKThreeFOne}{77.37$\pm$0.49}
\newcommand{\MoseiTealMoseiThreeBLoraKThreeMae}{0.6329$\pm$0.0060}
\newcommand{\MoseiTealMoseiThreeBLoraKThreeCorr}{0.6395$\pm$0.0081}
\newcommand{\MoseiTealMoseiThreeBLoraKThreeAccTwo}{79.54$\pm$0.68}

\newcommand{\MoseiTealMoseiSevenBLoraKTwoFOne}{76.63$\pm$1.50}
\newcommand{\MoseiTealMoseiSevenBLoraKTwoMae}{0.6383$\pm$0.0108}
\newcommand{\MoseiTealMoseiSevenBLoraKTwoCorr}{0.6343$\pm$0.0067}
\newcommand{\MoseiTealMoseiSevenBLoraKTwoAccTwo}{79.06$\pm$0.79}

\newcommand{\MoseiTealMoseiThirtyBLoraKFiveFOne}{75.66$\pm$0.48}
\newcommand{\MoseiTealMoseiThirtyBLoraKFiveMae}{0.6328$\pm$0.0043}
\newcommand{\MoseiTealMoseiThirtyBLoraKFiveCorr}{0.6342$\pm$0.0027}
\newcommand{\MoseiTealMoseiThirtyBLoraKFiveAccTwo}{77.61$\pm$0.46}

\title{Can Token Backbones Read Fixed Affective Features?}
\author{
    Yidan Huang\textsuperscript{\rm 1,\rm 2},
    Fei Wang\textsuperscript{\rm 3},
    Yuwen Bu\textsuperscript{\rm 1},
    Ge Yang\textsuperscript{\rm 1,\rm 2}\corresponding
}
\affiliations{
    \textsuperscript{\rm 1}School of Artificial Intelligence, University of Chinese Academy of Sciences, Beijing, China\\
    \textsuperscript{\rm 2}Institute of Automation, Chinese Academy of Sciences, Beijing, China\\
    \textsuperscript{\rm 3}Hithink RoyalFlush Information Network Co., Ltd., Hangzhou, China\\
    huangyidan25@mails.ucas.ac.cn, ge.yang@ia.ac.cn\\
    {\small\textbf{Code:}~\tealresource{github.com/YidanHAI/TEAL}\qquad
    \textbf{Models:}~\tealresource{huggingface.co/Danmel02/TEAL}}
}

\begin{document}
\maketitle

\begin{abstract}
Many affective-computing benchmarks provide fixed text, acoustic, and visual feature vectors produced upstream, then compare downstream readers of those released coordinates. This changes the question in experiments with large multimodal models (LMMs): without the native perception stack, is a pretrained token backbone doing multimodal understanding, or is it reading a non-native dense evidence code? We formulate this regime as an external dense evidence interface problem and use coordinate-native feature-space readers to mark supervised reading without token translation. On IEMOCAP and CMU-MOSEI, we use direct feature-to-token projection as a baseline and test how performance varies with token-statistic compatibility, evidence-slot bandwidth, missing-evidence semantics, reader routing, and dataset evidence structure. We instantiate this view with \method{} (Tokenized Evidence Alignment), a family of typed evidence-token interfaces with native-statistic calibration, learned missing tokens, slot expansion, semantic heads, and optional low-rank adaptation (LoRA) of the reader. Boundary controls show that no-backbone and random-init readers can match or exceed pretrained-frozen readers, so pretraining alone is not a stable source of performance in this short fixed-feature protocol. IEMOCAP shows an interface-sensitive gap reduction: widened evidence slots and reader adaptation reduce the token-translation gap. CMU-MOSEI gives the boundary case: gains are weaker and less monotonic, consistent with released features that are more text concentrated. These results position fixed-feature affective recognition as a diagnostic testbed for reading non-native dense evidence with token backbones.
\end{abstract}

\section{Introduction}

Many multimodal affective benchmarks begin from fixed dense text, acoustic, and visual features rather than raw words, frames, or waveforms. Downstream models are then compared as readers of these released coordinates \cite{busso2008iemocap,zadeh2018mosei}. This convention is useful: it makes systems comparable when upstream extraction is standardized and raw streams are not always part of the downstream protocol. It also creates a precise ambiguity for LMMs. Once perception has been replaced by external dense features, a downstream score mixes the quality of the released evidence with the ability of a token backbone to read that evidence after translation.

\begin{figure*}[t]
\centering
\includegraphics[width=0.9\textwidth]{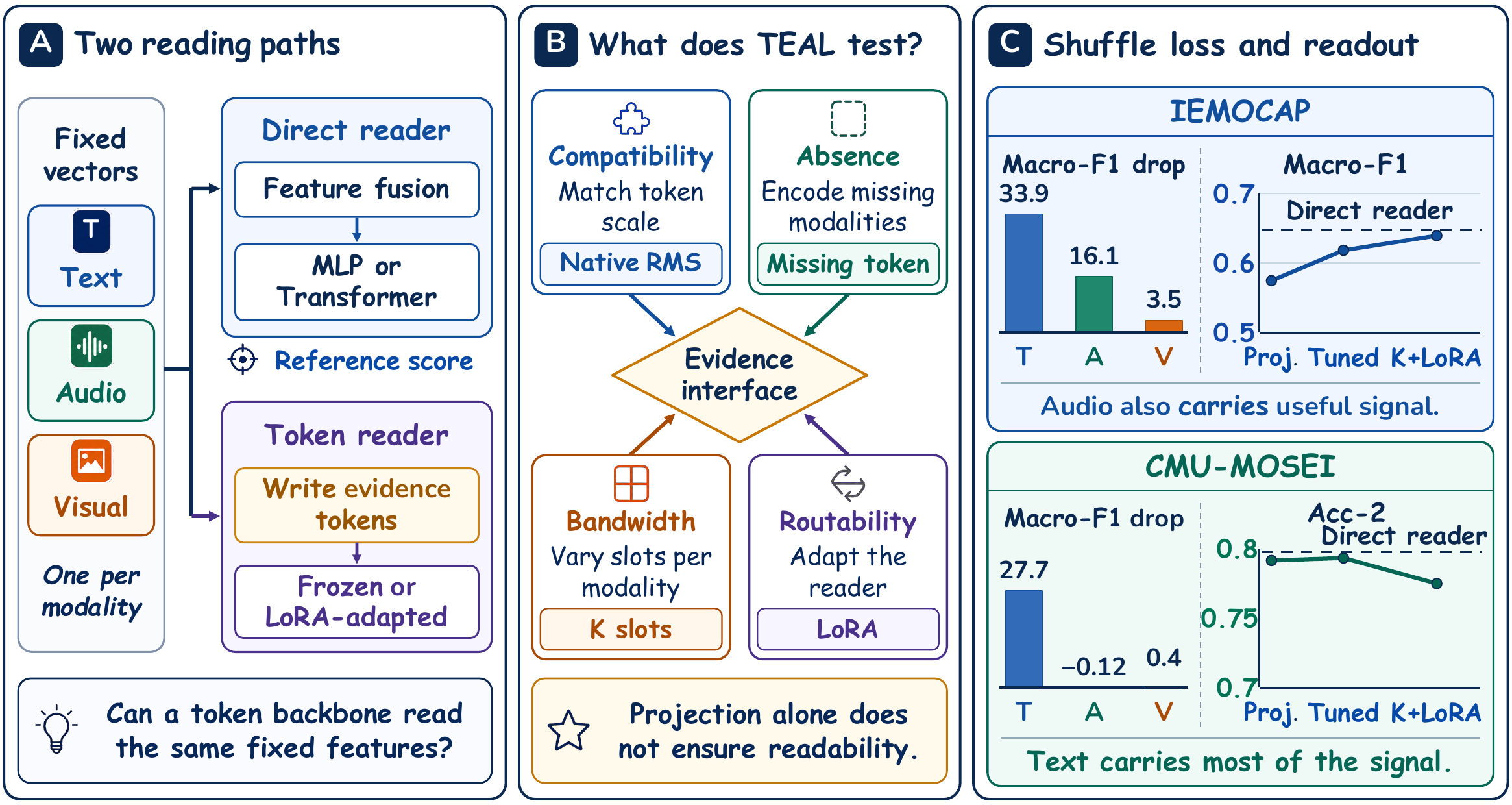}
\caption{External dense evidence interface. Released text, acoustic, and visual features are either read in native coordinates or translated into evidence tokens, separating feature availability, token-side readability, and dataset evidence structure.}
\label{fig:framework}
\end{figure*}

This regime is distinct from CLIP- or LLaVA-style pipelines. Modern LMMs use tokenizers, visual encoders, speech encoders, and learned projectors trained as receiver-facing interfaces for a pretrained backbone \cite{radford2021learning,liu2023visual,bai2023qwen,qwen2025technical}. Fixed affective features are different artifacts: they were produced by external systems for feature-space fusion studies, and their scale, modality identity, temporal compression, and missing-evidence semantics are not tied to the receiving token backbone. A projection can match hidden dimension while leaving readability unresolved.

We study this setting as \emph{external dense evidence adaptation}. Direct feature-space readers such as MLP, gated, tensor, Transformer, and learned-query adapters are trained in the released coordinates. We use the range spanned by these matched no-token-translation readers as a coordinate-native reference band: it marks what supervised readers can read before token translation is introduced. Token readers must additionally write the same evidence into a code their pretrained computation can route. The distinction is small in notation but large in interpretation: a low score can come from limited released evidence, an interface mismatch, or a reader that cannot route the translated code. This framing organizes the central empirical pattern: on IEMOCAP, the tuned MLP obtains \IemocapTunedMlpAcc{} accuracy and \IemocapTunedMlpFOne{} Macro-F1, while slot expansion and LoRA reduce the 30B token-reader gap (\IemocapTealThirtyBKFiveExpansionLoraAcc{} / \IemocapTealThirtyBKFiveExpansionLoraFOne{}). On CMU-MOSEI, text-only feature-space readers remain strong and adding non-text evidence slots is less monotonic.

The paper makes four contributions to this diagnostic view. First, it reframes fixed-feature affective recognition as an external dense evidence interface problem, separating native LMM perception from reading released multimodal features. Second, it turns the interface problem into testable axes: compatibility, bandwidth, routability, and missing-evidence semantics. Third, it gives coordinate-native, no-backbone, and random-init readers a methodological role as controls that separate supervised readout capacity from pretrained token computation. Fourth, it instantiates the view with \method{} and matched IEMOCAP/CMU-MOSEI evaluations across 3B/7B/30B token readers, showing an IEMOCAP gap-reduction case and a CMU-MOSEI boundary condition.

\section{Related Work}

\textbf{Fixed-Feature Affective Fusion.}
Multimodal affective computing has long used released text, acoustic, and visual representations as the object of fusion \cite{picard2000affective,busso2008iemocap,zadeh2018mosei}. One line studies direct feature interaction through tensor, memory, Transformer, and gated fusion \cite{zadeh2017tensor,zadeh2018mfn,tsai2019multimodal,Liu2023,wulamu2025mffe}. A second line adds dialogue structure, temporal context, or modality-invariant factors \cite{hazarika2020misa,joshi2022cogmen,nguyen2023corect,dutta2023hcam,dclf2025,he2025giamic,htrn2025,lei2024tmrn}. A third line studies incomplete or missing modalities with graph, contrastive, diffusion, reconstruction, and hypergraph mechanisms \cite{lian2023gcnet,wang2023dicmor,wang2023imder,crossgat2026,liu2024cifmmin,fu2025sdrgnn,qiu2025feddisc,yang2026camhg,wei2023fv2es}. These models differ architecturally, but their supervised readers operate directly in the released feature coordinates; they do not test whether the same evidence remains readable after token-side translation. Our feature-space readers follow this line as direct references; our question begins when the downstream reader is instead a pretrained token backbone.

\textbf{Native Multimodal LMM Interfaces.}
Native multimodal LMMs solve a different interface problem: their visual, speech, binding, and projection modules are trained as receiver-facing inputs to token computation \cite{radford2021learning,baevski2020wav2vec,radford2023whisper,alayrac2022flamingo,liu2023visual,dai2023blip2,ding2023instructblip,han2023imagebind,girdhar2023imagebind,bai2023qwen,liu2024gemini,qwen2025technical}. Affective LMMs and multimodal-integration surveys largely study regimes where raw inputs, instruction tuning, model-native adapters, or broad fusion recipes remain available \cite{li2024emoverse,huang2023emotionllama,ding2024emoomni,li2024fusion,pham2024multimodal,li2024affectivesurvey,multimodalaffectivesurvey2024}. These systems also illustrate why receiver-side token statistics matter: their projected modality tokens are learned with the backbone they feed. Fixed affective features are produced outside that loop, so projector-style attachment becomes an interface hypothesis to test; LoRA-style adaptation \cite{hu2021lora} then tests whether the reader can adjust its routing to this external code.

\section{External Evidence Interface Problem}
\label{sec:problem}

We consider a fixed-feature protocol in which utterance $i$ is represented by externally extracted evidence
\begin{equation}
    \mathbf{x}_i=(\mathbf{x}_{i,t},\mathbf{x}_{i,a},\mathbf{x}_{i,v}),
    \qquad \mathbf{x}_{i,m}\in\mathbb{R}^{d_m}.
\end{equation}
Here $m\in\{t,a,v\}$ indexes text, acoustic, and visual streams. Upstream extractors are fixed before training. A coordinate-native reader learns directly in these released coordinates:
\begin{equation}
    \hat{y}_i=h_{\phi}([\psi_t(\mathbf{x}_{i,t})\parallel
    \psi_a(\mathbf{x}_{i,a})\parallel\psi_v(\mathbf{x}_{i,v})]).
\end{equation}
MLP, gated, tensor, Transformer, and bridge readers all fit this form with different fusion operators. Their role is methodological: they define a no-token-translation reference for supervised reading in the released coordinates.

A token-backbone reader introduces an additional interface. Let $B_{\Theta}$ be a pretrained backbone with hidden size $d_B$, and let $\mathbf{r}_i\in\{0,1\}^{3}$ record which of the text, acoustic, and visual streams are present. A writer $T_{\omega}$ maps fixed evidence into receiver-dimensional evidence tokens,
\begin{align}
    \mathbf{Z}_i&=T_{\omega}(\mathbf{x}_{i,t},\mathbf{x}_{i,a},\mathbf{x}_{i,v},\mathbf{r}_i)
    \in\mathbb{R}^{N\times d_B},\\
    \hat{y}_i&=g_{\eta}(\mathrm{pool}(B_{\Theta+\Delta\Theta}(\mathbf{Z}_i))).
\end{align}
Here $\Delta\Theta=0$ for frozen readers and denotes LoRA updates for adapted readers; $\mathrm{pool}(\cdot)$ summarizes output states, and $g_{\eta}$ is the supervised classifier or regressor. We use the backbone as a hidden-state reader rather than an autoregressive generator because the inputs are dense evidence vectors and the targets are supervised affective labels or sentiment scores. The central design object is $T_{\omega}$: matching the hidden dimension is the attachment step, while readability depends on how the evidence code enters token computation.

This gap between attachment and readability leads to four testable interface conditions. \textbf{Compatibility} asks whether evidence tokens have statistics the backbone can process; in a pre-normalization block, $\mathbf{H}^{1}=\mathbf{Z}+F_{\Theta}(\mathrm{LN}(\mathbf{Z}))$, so residual-stream scale remains part of the input language. \textbf{Bandwidth} asks how many evidence slots expose the already-compressed code. Let $K$ denote evidence slots per modality, so the typed writer below has $N=3K$ tokens, and let $d_k$ denote an attention-head dimension. For deterministic writers, with $\mathbf{X}$ denoting the released feature tuple, $Y\!\rightarrow\!(\mathbf{X},\mathbf{r})\!\rightarrow\!\mathbf{Z}$ gives $I(Y;\mathbf{Z})\le I(Y;\mathbf{X},\mathbf{r})$, while a single-head pre-softmax score matrix over the written tokens is rank-limited by $\min(3K,d_k)$. These observations are used operationally: they motivate compatibility, bandwidth, and rank diagnostics rather than serving as a standalone theory of accuracy. \textbf{Routability} asks whether the reader maps evidence-token differences into task states; frozen readers keep this routing fixed, while LoRA updates test lightweight adaptation. \textbf{Missing-evidence semantics} asks how absence is written, since a hard zero is a coordinate value rather than a learned token-side absence symbol. Figure~\ref{fig:teal-framework} instantiates these conditions as an instrumented interface.

This distinction is what makes the setting different from a plain projector baseline. A projector-only view asks whether a dense vector can be attached to a backbone input. The interface view asks a sharper question: after attachment, is the code statistically compatible, wide enough, semantically typed, and routed by the reader? It also fixes the role of direct feature-space readers: they show how the released coordinates behave when no token translation is required. The experiments use direct readers as a reference on the released features, then vary compatibility, bandwidth, and reader adaptation within token readers.

\section{Method}
\label{sec:method}

\begin{figure*}[t]
\centering
\includegraphics[width=0.9\textwidth]{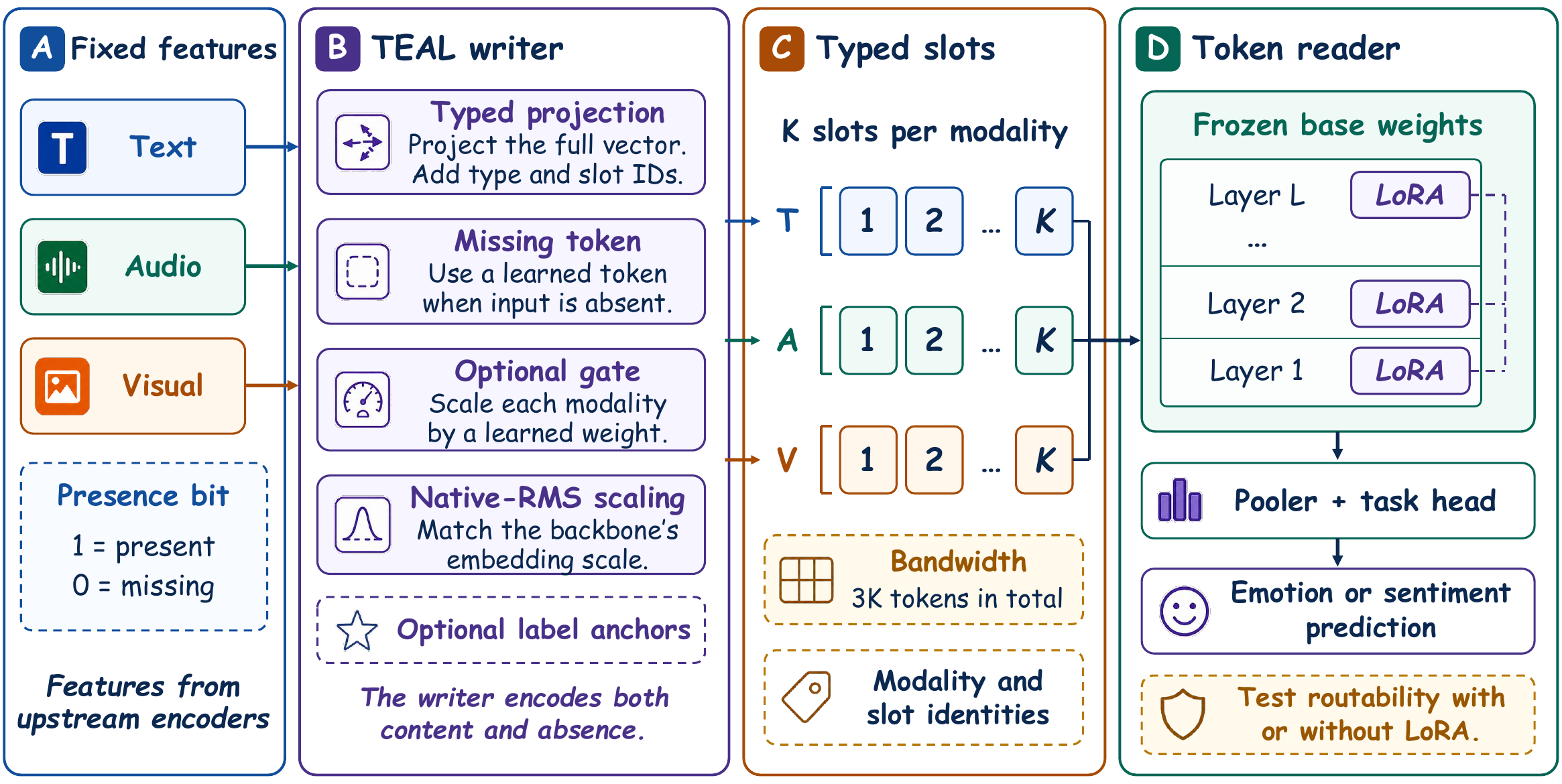}
\caption{The full-vector \method{} interface. Text, acoustic, and visual vectors are written into $K$ typed slots with learned absence symbols, native-statistic calibration, optional gates or label anchors, and frozen or LoRA-adapted readers, instantiating compatibility, absence semantics, bandwidth, and routing tests.}
\label{fig:teal-framework}
\end{figure*}

\method{} implements $T_{\omega}$ as a typed evidence-token writer. Its slots are communication slots for released features, not recovered words, frames, or temporal segments. In the full-vector interface in Figure~\ref{fig:teal-framework}, each slot is projected from the entire vector for its modality. For modality $m$ and slot $k$,
\begin{align}
\tilde{\mathbf{z}}_{i,m,k}
&=r_{i,m}g_{i,m}(P_{m,k}(\mathbf{x}_{i,m})+\mathbf{u}_m+\mathbf{q}_k)\notag\\
&\quad +(1-r_{i,m})\mathbf{M}_{m,k},
\end{align}
where $r_{i,m}\in\{0,1\}$ is the modality-presence bit, $P_{m,k}$ is a lightweight projector, $\mathbf{u}_m$ and $\mathbf{q}_k$ mark modality and slot identity, $g_{i,m}$ is an optional learned scalar gate set to $1$ in no-gate ablations, and $\mathbf{M}_{m,k}$ is a learned missing token. The sequence is ordered as $[\tilde{\mathbf{z}}_{t,1:K};\tilde{\mathbf{z}}_{a,1:K};\tilde{\mathbf{z}}_{v,1:K}]$, so $N=3K$. Native-RMS calibration rescales the code to the backbone embedding RMS $\rho_B$ via $\mathbf{Z}_i=\rho_B\mathrm{LN}(\tilde{\mathbf{Z}}_i)$; anchor variants add feature residuals around mean embeddings of short modality phrases. The full-vector IEMOCAP readers in Tables~\ref{tab:main_results} (3B and 7B) and~\ref{tab:component_ablation} use learned-query pooling, a label-prototype semantic head, and an auxiliary classifier. The full-vector CMU-MOSEI readers use query pooling and an $L_1$ regression head. Frozen variants train only the writer, pooler, and task heads; adapted variants add LoRA to query/value projections with rank $8$, $\alpha=16$, and dropout $0.05$. The fixed-bandwidth branch varies gates, missing tokens, calibration, anchors, and LoRA.

The IEMOCAP bandwidth sweeps in Table~\ref{tab:bandwidth_sweeps} and the 30B $K=5$ rows in Table~\ref{tab:main_results} use a chunked interface. Each modality vector is split into $K$ chunks, which are projected separately and interleaved by modality. The reader uses mean pooling and an MLP head. These runs use no native-RMS calibration, learned missing tokens, or modality dropout. The supplement lists the training settings for both interfaces.

\section{Experiments}
\label{sec:experiments}

\textbf{Setup.}
IEMOCAP is evaluated as six-class fixed-feature emotion classification over 5{,}881 utterances from 120 dialogs, using dialog-level 3-fold cross-validation with 80 dialogs for training and 40 for validation per fold and feature dimensions 1024/1582/342 for text/audio/visual. For the main comparisons, we select the epoch with the highest Macro-F1 on each validation fold and report its scores on that fold. We select configurations by mean Macro-F1 across the three folds. CMU-MOSEI uses the official 16{,}315/1{,}871/4{,}654 train/validation/test split for sentiment regression and derived binary metrics, with feature dimensions 300/74/35. We select on the validation set and report test scores. Within each dataset, readers use the same pre-extracted utterance-level features for the modalities they receive. Normalization is fit on training data only. The supplement gives feature sources, training settings, per-fold scores, paired comparisons, and related results under other protocols.

The experimental order follows the interface question. We first establish the coordinate-native reference band and cross-backbone coverage under matched fixed features. We then inspect the evidence structure of the released coordinates, because a token interface can only expose what the upstream feature protocol leaves available. Next, fixed-bandwidth ablations test compatibility, missing-evidence semantics, and reader adaptation without changing the dataset. Finally, bandwidth sweeps ask whether a wider evidence code becomes useful once the reader can route it. The same diagnostic chain yields the IEMOCAP gap-reduction case and the CMU-MOSEI boundary condition.

\begin{table*}[ht]
\centering
\small
\makebox[\linewidth][l]{\textbf{(a) IEMOCAP classification.}}
\begin{tabular}{llccc}
\toprule
\rowcolor{headerrow}
\textbf{Block} & \textbf{Reader} & \textbf{Setting} & \textbf{Acc. (\%) $\uparrow$} & \textbf{Macro-F1 (\%) $\uparrow$}\\
\midrule
\rowref
Feature-space & Standard MLP-EMO & concatenated features & \shadesecond{\IemocapMlpBaselineAcc} & \shadesecond{\IemocapMlpBaselineFOne}\\
\rowref
Feature-space & Tuned MLP adapter & strongest tested MLP & \shadebest{\IemocapTunedMlpAcc} & \shadebest{\IemocapTunedMlpFOne}\\
\rowref
Feature-space & Gated fusion & learned modality gates & \IemocapGatedFusionAcc & \IemocapGatedFusionFOne\\
\rowref
Feature-space & TFN-lite & low-rank tensor interaction & \IemocapTfnLiteAcc & \IemocapTfnLiteFOne\\
\rowref
Feature-space & 3-token Transformer & task-trained token reader & \IemocapThreeTokenTransformerAcc & \IemocapThreeTokenTransformerFOne\\
Bridge & Learned-query bridge & non-LMM query connector & \IemocapLearnedQueryBridgeAcc & \IemocapLearnedQueryBridgeFOne\\
\midrule
Token backbone & \method{} 3B & native-RMS calibrated reader & \IemocapTealThreeBNativeRmsAcc & \IemocapTealThreeBNativeRmsFOne\\
Token backbone & \method{} 7B & native-RMS + LoRA & \IemocapTealSevenBLoraNativeRmsAcc & \IemocapTealSevenBLoraNativeRmsFOne\\
\rowdiag
Token backbone & \method{} 30B & $K=5$ frozen expansion & \IemocapTealThirtyBFrozenKFiveAcc & \IemocapTealThirtyBFrozenKFiveFOne\\
\rowmethod
Token backbone & \method{} 30B & $K=5$ expansion + LoRA & \second{\IemocapTealThirtyBKFiveExpansionLoraAcc} & \second{\IemocapTealThirtyBKFiveExpansionLoraFOne}\\
\bottomrule
\end{tabular}
\smallskip
\makebox[\linewidth][l]{\textbf{(b) CMU-MOSEI sentiment regression and derived binary metrics.}}
\begin{tabular}{llcccc}
\toprule
\rowcolor{headerrow}
\textbf{Block} & \textbf{Reader} & \textbf{MAE $\downarrow$} & \textbf{Corr. $\uparrow$} & \textbf{Acc-2 $\uparrow$} & \textbf{Macro-F1 $\uparrow$}\\
\midrule
\rowref
Feature-space & MLP all modalities & \MoseiMlpAllModalitiesMae & \MoseiMlpAllModalitiesCorr & \MoseiMlpAllModalitiesAccTwo & \MoseiMlpAllModalitiesFOne\\
\rowref
Feature-space & MLP text only & \MoseiMlpTextOnlyMae & \shadesecond{\MoseiMlpTextOnlyCorr} & \shadebest{\MoseiMlpTextOnlyAccTwo} & \shadebest{\MoseiMlpTextOnlyFOne}\\
\rowref
Feature-space & Gated fusion & \MoseiGatedFusionMae & \MoseiGatedFusionCorr & \shadesecond{\MoseiGatedFusionAccTwo} & \shadesecond{\MoseiGatedFusionFOne}\\
\rowref
Feature-space & TFN-lite & \shadebest{\MoseiTfnLiteMae} & \shadebest{\MoseiTfnLiteCorr} & \MoseiTfnLiteAccTwo & \MoseiTfnLiteFOne\\
\rowref
Feature-space & 3-token Transformer & \MoseiThreeTokenTransformerMae & \MoseiThreeTokenTransformerCorr & \MoseiThreeTokenTransformerAccTwo & \MoseiThreeTokenTransformerFOne\\
Bridge & Learned-query bridge & \second{\MoseiLearnedQueryBridgeMae} & \MoseiLearnedQueryBridgeCorr & \MoseiLearnedQueryBridgeAccTwo & \MoseiLearnedQueryBridgeFOne\\
\rowdiag
Cross-backbone & Llama-3.2-Vision $K=1$ & \MoseiLlamaThreeTwoVisionKOneMae & \MoseiLlamaThreeTwoVisionKOneCorr & \MoseiLlamaThreeTwoVisionKOneAccTwo & \MoseiLlamaThreeTwoVisionKOneFOne\\
\rowdiag
Cross-backbone & Llama-3.2-Vision $K=1$ + RMS & \MoseiLlamaThreeTwoVisionKOneNativeRmsMae & \MoseiLlamaThreeTwoVisionKOneNativeRmsCorr & \MoseiLlamaThreeTwoVisionKOneNativeRmsAccTwo & \MoseiLlamaThreeTwoVisionKOneNativeRmsFOne\\
\rowdiag
Cross-backbone & Llama-3.2-Vision \method{} $K=4$ + RMS & \MoseiLlamaThreeTwoVisionTealKFourNativeRmsMae & \MoseiLlamaThreeTwoVisionTealKFourNativeRmsCorr & \MoseiLlamaThreeTwoVisionTealKFourNativeRmsAccTwo & \MoseiLlamaThreeTwoVisionTealKFourNativeRmsFOne\\
\midrule
Token backbone & \method{} 3B frozen $K=1$ & \MoseiTealMoseiThreeBFrozenKOneMae & \MoseiTealMoseiThreeBFrozenKOneCorr & \MoseiTealMoseiThreeBFrozenKOneAccTwo & \MoseiTealMoseiThreeBFrozenKOneFOne\\
\rowmethod
Token backbone & \method{} 3B LoRA $K=3$ & \MoseiTealMoseiThreeBLoraKThreeMae & \MoseiTealMoseiThreeBLoraKThreeCorr & \MoseiTealMoseiThreeBLoraKThreeAccTwo & \MoseiTealMoseiThreeBLoraKThreeFOne\\
Token backbone & \method{} 7B LoRA $K=2$ & \MoseiTealMoseiSevenBLoraKTwoMae & \MoseiTealMoseiSevenBLoraKTwoCorr & \MoseiTealMoseiSevenBLoraKTwoAccTwo & \MoseiTealMoseiSevenBLoraKTwoFOne\\
Token backbone & \method{} 30B LoRA $K=5$ & \MoseiTealMoseiThirtyBLoraKFiveMae & \MoseiTealMoseiThirtyBLoraKFiveCorr & \MoseiTealMoseiThirtyBLoraKFiveAccTwo & \MoseiTealMoseiThirtyBLoraKFiveFOne\\
\bottomrule
\end{tabular}
\caption{Matched fixed-feature results. Feature-space rows are no-token-translation references; token-backbone rows read the same released features after token translation.}
\label{tab:main_results}
\label{tab:iemocap_main}
\label{tab:mosei_main}
\end{table*}

\subsection{Main Comparisons and Reader Coverage}

Table~\ref{tab:main_results} compares readers on the same released feature sets. On IEMOCAP, the tuned MLP is the strongest coordinate-native reader in our tested family, but gated fusion, TFN-lite, the small Transformer, and the learned-query bridge form a nearby no-token-translation range. The token-backbone rows show how the gap to this range changes with the interface and reader: calibrated 3B remains below the strongest coordinate-native rows, 30B frozen expansion narrows the gap, and 30B expansion plus LoRA is the best tested token endpoint. Boundary controls in the supplement sharpen the interpretation: no-backbone projected-token readouts reach $65.41/64.14$ and $65.25/64.46$, while random-init frozen 3B/7B readers reach $62.92/63.92$ Macro-F1 and exceed the corresponding pretrained-frozen rows. High scores in this local regime therefore should not be attributed to pretraining alone; they also reflect supervised writer/readout capacity, short-sequence reader structure, and task-specific routing.

On CMU-MOSEI, the same comparison gives a boundary condition. Feature-space readers remain highly competitive, and text-only MLP gives the best Acc-2 and Macro-F1 among matched rows. Llama-3.2 and \method{} show that the feature-to-token reading protocol applies to sentiment regression, but the evaluated token-backbone variants remain below the strongest feature-space readers. Later diagnostics indicate that the released MOSEI features are more text concentrated, so additional non-text slots have weaker marginal value.

\begin{table}[t]
\centering
\small
\setlength{\tabcolsep}{1.6pt}
\begin{tabular}{@{}clcc@{}}
\toprule
\rowcolor{headerrow}
\textbf{Group} & \textbf{Reader} & \textbf{Acc.} & \textbf{Macro-F1}\\
\midrule
\rowref
MLP & 5 seeds $\times$ 3 folds & $65.97{\pm}1.59$ & $64.76{\pm}1.31$\\
& 3-token Transformer, depth 2 & $64.54{\pm}1.64$ & $63.19{\pm}1.28$\\
& 3-token Transformer, depth 6 & \second{$64.56{\pm}1.66$} & \second{$63.78{\pm}1.48$}\\
\multirow[c]{-3}{*}{\shortstack[c]{Feature-\\space}}
& late fusion & $62.39{\pm}1.32$ & $60.87{\pm}1.12$\\
\midrule
\rowdiag
& LLaVA TEAL$_{K=4}$ & \IemocapLlavaTealKFourNativeRmsAcc & \IemocapLlavaTealKFourNativeRmsFOne\\
\rowdiag
& LLaVA TEAL$_{K=4}$ + LoRA & \IemocapLlavaTealKFourNativeRmsLoraAcc & \IemocapLlavaTealKFourNativeRmsLoraFOne\\
\rowdiag
& Llama-3.2-Vision$_{K=1}$ & \IemocapLlamaThreeTwoVisionKOneNativeRmsAcc & \IemocapLlamaThreeTwoVisionKOneNativeRmsFOne\\
\rowdiag
\multirow[c]{-4}{*}{\shortstack[c]{Cross-\\backbone}}
& Llama-3.2-Vision TEAL$_{K=4}$ & \IemocapLlamaThreeTwoVisionTealKFourNativeRmsAcc & \IemocapLlamaThreeTwoVisionTealKFourNativeRmsFOne\\
\bottomrule
\end{tabular}
\caption{Reader coverage on IEMOCAP. Controls vary seed, feature-space architecture, and token-backbone family. All cross-backbone rows use RMS calibration.}
\label{tab:reader_coverage}
\end{table}

Table~\ref{tab:reader_coverage} gives the reference range a concrete role. MLP is the simplest coordinate-native adapter, and the nearby small-reader rows show that the reference is not tied to one feature-space architecture. LLaVA and Llama-3.2 transfer checks show that changing the token backbone changes the score while keeping the same fixed-feature-to-token question.

Recent source-protocol numbers use different splits, label spaces, feature extractors, or missing-modality assumptions, so we report them in the supplement and base the claims below on matched rows sharing our features and protocols.

\subsection{Evidence Structure}

The next question is how usable label signal is distributed across the released modality streams before token translation. Table~\ref{tab:evidence_structure} probes this protocol by masking or isolating modalities. Text is the strongest single stream in both datasets, but IEMOCAP still benefits from full multimodal fusion: all-modality Macro-F1 stays several points above text-only. CMU-MOSEI is sharper: text-only is close to all-modality performance, while audio-only and visual-only collapse for feature-space, bridge, and token readers. This motivates treating MOSEI as a boundary condition with a different released-evidence structure from IEMOCAP.

\begin{table}[t]
\centering
\small
\setlength{\tabcolsep}{2.0pt}
\begin{tabular}{@{}lccccccc@{}}
\toprule
\rowcolor{headerrow}
& & \multicolumn{3}{c}{\textbf{Without}} & \multicolumn{3}{c@{}}{\textbf{Only}}\\
\cmidrule(lr){3-5}\cmidrule(l){6-8}
\rowcolor{headerrow}
\textbf{Reader}
& \textbf{All}
& \shadediag{T}
& \textbf{A}
& \textbf{V}
& \textbf{T}
& \textbf{A}
& \textbf{V}\\
\midrule
\multicolumn{8}{@{}l@{}}{\textbf{IEMOCAP}}\\

MLP
& $64.89$
& $44.25$
& $59.51$
& $63.13$
& $57.51$
& $38.09$
& $26.72$\\

Transformer
& $63.04$
& $42.86$
& $57.01$
& $61.57$
& $55.81$
& $37.46$
& $28.46$\\

Query bridge
& $62.59$
& $42.39$
& $57.60$
& $61.30$
& $55.82$
& $37.78$
& $28.11$\\

\midrule
\multicolumn{8}{@{}l@{}}{\textbf{CMU-MOSEI}}\\

MLP
& $78.57$
& $49.38$
& $78.62$
& $78.30$
& $78.38$
& $47.62$
& $41.18$\\

Query bridge
& $77.37$
& $39.83$
& $77.51$
& $77.49$
& $77.86$
& $39.33$
& $38.81$\\

\rowmethod
\method{} 3B LoRA
& $77.37$
& $44.01$
& $77.20$
& $76.92$
& $77.10$
& $41.66$
& $38.73$\\

\bottomrule
\end{tabular}
\caption{Missing-modality stress tests, Macro-F1. Entries are point estimates; corresponding standard deviations are in the supplement. All rows use the released fixed features; masking removes one modality at evaluation, while ``only'' keeps one modality. Transformer: 3 tokens; TEAL: $K=3$.}
\label{tab:evidence_structure}
\end{table}

With audio as the only input at evaluation, an MLP trained on audio alone scores 4.41 Macro-F1 points higher on IEMOCAP and 4.32 higher on CMU-MOSEI than an MLP trained on all modalities with modality dropout of 0.2 (supplement).

Table~\ref{tab:shuffle_control} complements masking by keeping the MLP reader fixed and permuting one modality across examples, preserving that stream’s marginal distribution while breaking sample-level pairing. Shuffling text causes the largest collapse in both datasets; on IEMOCAP, shuffling audio also produces a clear drop, whereas on CMU-MOSEI, audio and visual shuffles remain close to aligned-input performance. This control estimates where sample-specific signal is available to a coordinate-native reader and shows that the value of non-text evidence differs sharply across datasets.

\begin{table}[b]
\centering
\small
\setlength{\tabcolsep}{2.4pt}
\begin{tabular}{llcc}
\toprule
\rowcolor{headerrow}
\textbf{Dataset} & \textbf{Validation/test input} & \textbf{Primary} & \textbf{Macro-F1}\\
\midrule
\rowref
IEMOCAP & aligned features & \IemocapFeatureShuffleMlpAllAcc & \IemocapFeatureShuffleMlpAllFOne\\
IEMOCAP & shuffle text & \IemocapFeatureShuffleMlpShuffleTextAcc & \IemocapFeatureShuffleMlpShuffleTextFOne\\
IEMOCAP & shuffle audio & \IemocapFeatureShuffleMlpShuffleAudioAcc & \IemocapFeatureShuffleMlpShuffleAudioFOne\\
IEMOCAP & shuffle visual & \IemocapFeatureShuffleMlpShuffleVisualAcc & \IemocapFeatureShuffleMlpShuffleVisualFOne\\
IEMOCAP & shuffle each modality & \IemocapFeatureShuffleMlpShuffleEachAcc & \IemocapFeatureShuffleMlpShuffleEachFOne\\
\midrule
\rowref
CMU-MOSEI & aligned features & \MoseiFeatureShuffleMoseiMlpAllAccTwo & \MoseiFeatureShuffleMoseiMlpAllFOne\\
CMU-MOSEI & shuffle text & \MoseiFeatureShuffleMoseiMlpShuffleTextAccTwo & \MoseiFeatureShuffleMoseiMlpShuffleTextFOne\\
CMU-MOSEI & shuffle audio & \MoseiFeatureShuffleMoseiMlpShuffleAudioAccTwo & \MoseiFeatureShuffleMoseiMlpShuffleAudioFOne\\
CMU-MOSEI & shuffle visual & \MoseiFeatureShuffleMoseiMlpShuffleVisualAccTwo & \MoseiFeatureShuffleMoseiMlpShuffleVisualFOne\\
CMU-MOSEI & shuffle each modality & \MoseiFeatureShuffleMoseiMlpShuffleEachAccTwo & \MoseiFeatureShuffleMoseiMlpShuffleEachFOne\\
\bottomrule
\end{tabular}
\caption{Test-time feature-shuffle controls. IEMOCAP reports Acc./Macro-F1; CMU-MOSEI reports Acc-2/Macro-F1.}
\label{tab:shuffle_control}
\end{table}

\begin{table}[t]
\centering
\small
\setlength{\tabcolsep}{3.2pt}
\begin{tabular}{lccccc}
\toprule
\rowcolor{headerrow}
\textbf{Model} & \textbf{All} & \textbf{w/o T} & \textbf{w/o A} & \textbf{w/o V} & \textbf{$\Delta_T$}\\
\midrule
\method{} 3B direct & 61.46 & 35.73 & 48.97 & 59.06 & 25.73\\
\method{} 7B direct & 61.45 & 28.80 & 42.94 & 56.95 & \shadediag{32.65}\\
\method{} 30B direct & \second{64.94} & 33.60 & 56.83 & 63.82 & 31.34\\
\rowref
Standard MLP-EMO & \best{66.19} & \best{44.33} & \best{58.38} & \best{64.83} & \best{21.86}\\
\bottomrule
\end{tabular}
\caption{Frozen-reader modality reliance on IEMOCAP: accuracy after masking one modality only at inference time.}
\label{tab:modality_ablation_inference}
\end{table}

Table~\ref{tab:modality_ablation_inference} identifies a concrete token-side behavior for the interface ablations: with the same fixed features, frozen token readers are more sensitive to text removal than MLP-EMO.

MLP accuracy varies by about one point across common projection widths (supplement). Visual features, the shortest input vector, have the highest mean attribution share after normalization by input dimension.

\subsection{Interface Diagnostics}

If the released evidence is usable, the next question is what limits token-side use. Table~\ref{tab:component_ablation} varies the full-vector interface and reader adaptation on IEMOCAP at a fixed $K=4$. Direct typed-token projection underperforms; gate, missing-token, LoRA, and native-RMS variants change performance without changing the dataset, labels, or backbone family. The anchor row is comparable to pure native-RMS calibration, making phrase-centered initialization a control rather than a main driver. The 7B and 30B rows show that gains at fixed bandwidth also vary with the interface and reader adaptation.

\begin{table}[t]
\centering
\small
\setlength{\tabcolsep}{2.2pt}
\begin{tabular}{clcc}
\toprule
\rowcolor{headerrow}
\textbf{Backbone} & \textbf{Interface} & \textbf{Acc.} & \textbf{Macro-F1}\\
\midrule
3B & typed tokens & \IemocapTealThreeBKFourAcc & \IemocapTealThreeBKFourFOne\\
3B & no gates & \IemocapTealThreeBKFourNoGatesAcc & \IemocapTealThreeBKFourNoGatesFOne\\
3B & missing tokens & \IemocapTealThreeBKFourMissingTokensAcc & \IemocapTealThreeBKFourMissingTokensFOne\\
3B & missing tokens + LoRA & \IemocapTealThreeBKFourMissingTokensLoraAcc & \IemocapTealThreeBKFourMissingTokensLoraFOne\\
\rowmethod
3B & missing tok. + native-RMS & \best{\IemocapTealThreeBNativeRmsAcc} & \best{\IemocapTealThreeBNativeRmsFOne}\\
3B & anchor + native-RMS & \IemocapTealThreeBAnchorNativeRmsAcc & \IemocapTealThreeBAnchorNativeRmsFOne\\
3B & native-RMS + LoRA & \IemocapTealThreeBLoraNativeRmsAcc & \IemocapTealThreeBLoraNativeRmsFOne\\
\midrule
7B & missing tokens & \IemocapTealSevenBKFourMissingTokensAcc & \IemocapTealSevenBKFourMissingTokensFOne\\
7B & missing tokens + LoRA & \IemocapTealSevenBKFourMissingTokensLoraAcc & \IemocapTealSevenBKFourMissingTokensLoraFOne\\
\rowmethod
7B & native-RMS + LoRA & \IemocapTealSevenBLoraNativeRmsAcc & \IemocapTealSevenBLoraNativeRmsFOne\\
\midrule
30B & missing tokens & \IemocapTealThirtyBKFourMissingTokensAcc & \IemocapTealThirtyBKFourMissingTokensFOne\\
30B & missing tokens + LoRA & \IemocapTealThirtyBKFourMissingTokensLoraAcc & \IemocapTealThirtyBKFourMissingTokensLoraFOne\\
30B & native-RMS & \IemocapTealThirtyBNativeRmsAcc & \IemocapTealThirtyBNativeRmsFOne\\
30B & native-RMS + LoRA & \IemocapTealThirtyBLoraNativeRmsAcc & \IemocapTealThirtyBLoraNativeRmsFOne\\
\bottomrule
\end{tabular}
\caption{Fixed-bandwidth IEMOCAP interface controls at $K=4$. Cells report Acc./Macro-F1.}
\label{tab:component_ablation}
\end{table}

\begin{figure}[t]
\centering
\includegraphics{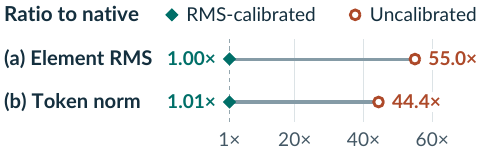}
\caption{Token-statistic compatibility. Direct projections can shift evidence-token norms away from native embedding scale; native-RMS calibration restores that scale before reading.}
\label{fig:token-rms}
\end{figure}

Figure~\ref{fig:token-rms} targets compatibility as one boundary condition. Calibration corrects input-code scale, but the downstream gain still depends on the reader and task head, and it cannot restore information removed by upstream feature extraction.

LoRA instead tests whether the pretrained reader can adjust its routing without changing the evidence bandwidth. For the direct $N=3$ IEMOCAP reader (Table~\ref{tab:lora_systematic}), accuracy rises at all three scales; Macro-F1 rises at 3B and changes little at 7B and 30B. This motivates testing reader adaptation together with wider evidence slots.

\begin{table}[t]
\centering
\small
\setlength{\tabcolsep}{3.5pt}
\begin{tabular}{lcc}
\toprule
\rowcolor{headerrow}
\textbf{Backbone} & \textbf{Frozen} & \textbf{+LoRA}\\
\midrule
3B & 61.49 / 60.32 & \second{62.03 / 60.97}\\
7B & 61.38 / \second{60.78} & \second{62.16} / 60.70\\
30B & 64.77 / 63.59 & \shadebest{65.06 / 63.67}\\
\midrule
\rowref
Standard MLP-EMO & \multicolumn{2}{c}{\best{65.68 / 64.32}}\\
\bottomrule
\end{tabular}
\caption{Reader adaptation before bandwidth expansion. Cells report IEMOCAP Acc./Macro-F1 for the direct $N=3$ reader setting.}
\label{tab:lora_systematic}
\end{table}

\subsection{Bandwidth and Routability}

Finally, after compatibility controls improve the input code, does the reader need more places to write the already-compressed evidence? Table~\ref{tab:bandwidth_sweeps} separates expansion alone from expansion with reader adaptation. IEMOCAP gives the gap-reduction case: 30B frozen expansion is already close to the direct-reader range, and expansion plus LoRA gives the best tested token endpoint. On CMU-MOSEI, adding slots yields less consistent gains across the tested 3B, 7B, and 30B readers (see supplement), in line with the stronger text concentration in Table~\ref{tab:evidence_structure}.

At $K=4$, the IEMOCAP 30B+LoRA readers score 61.20\% Macro-F1 with the full-vector configuration in Table~\ref{tab:component_ablation} and 63.80\% with the chunked configuration in Table~\ref{tab:bandwidth_sweeps}.

\begin{table}[t]
\centering
\small
\setlength{\tabcolsep}{1.9pt}
\begin{tabular}{clccccc}
\toprule
\rowcolor{headerrow}
\textbf{Dataset}
& \textbf{Reader}
& \textbf{$K=1$}
& \textbf{$K=2$}
& \textbf{$K=3$}
& \textbf{$K=4$}
& \textbf{$K=5$} \\
\midrule

& 3B frozen
& 60.04
& 61.59
& 61.80
& 62.03
& 61.17 \\

& 7B frozen
& 59.95
& 62.10
& 61.78
& 62.32
& 62.58 \\

\rowdiag
& 30B frozen
& 63.60
& 64.16
& 64.23
& 63.30
& 63.77 \\

\rowmethod
\multirow{-4}{*}{%
  \rotatebox[origin=c]{90}{IEMOCAP}%
}
& 30B + LoRA
& 63.40
& 63.71
& 63.67
& 63.80
& \shadebest{65.03} \\

\midrule

& 3B frozen
& 77.00
& 76.90
& 75.70
& 76.07
& 76.92 \\

& 7B LoRA
& 74.01
& 76.63
& 74.89
& 73.69
& 74.32 \\

\rowmethod
\multirow[c]{-3}{*}{%
  \rotatebox[origin=c]{90}{%
    \shortstack[c]{CMU \\MOSEI}%
  }%
}
& 30B LoRA
& 74.93
& 75.78
& 75.01
& 75.41
& 75.66 \\

\bottomrule
\end{tabular}
\caption{Bandwidth sweeps (mean Macro-F1). Standard deviations and additional metrics are reported in the appendix.}
\label{tab:bandwidth_sweeps}
\end{table}

The supplement gives the full boundary controls, the matched hard-zero vs.\ learned-absence comparison, and the shared-projector $K$ sweep. With a frozen 7B reader and $K=5$, chunk projection scores 61.82\% mean Macro-F1 on IEMOCAP and a shared projector with slot embeddings scores 60.03\%, with about 10.6 million projector parameters in each case. A separate 30B+LoRA comparison uses the same chunk projection, mean pooling, and MLP design on both datasets: from $K=1$ to $K=5$, IEMOCAP mean Macro-F1 and CMU-MOSEI mean absolute error both rise.

\section{Analysis}
\label{sec:analysis}

The central point of the experiments is that a fixed-feature LMM score is not a property of the backbone alone. It is a joint outcome of the released evidence, the translation into token space, and the reader's ability to route the translated code. The diagnostic path makes this joint outcome readable. Coordinate-native readers establish how much supervised signal can be read in the released coordinates; modality stress tests show where that signal resides; interface ablations and bandwidth sweeps test whether the same evidence can enter token computation. A token endpoint is therefore most interpretable after feature availability, evidence concentration, compatibility, bandwidth, and routing have been separated.

\begin{figure}[t]
\centering
\includegraphics[width=\columnwidth]{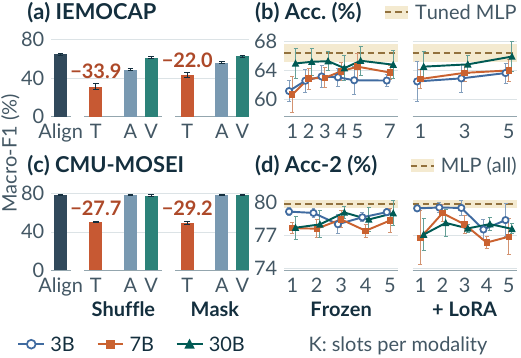}
\caption{Evidence diagnostics. Shuffle and mask drops in (a,c) use matched aligned scores; (b,d) compare token-reader $K$ sweeps with coordinate-native bands.}
\label{fig:evidence-diagnostic}
\end{figure}

Figure~\ref{fig:evidence-diagnostic} shows why the two datasets should be read together. Text disruption causes the largest drop in both datasets, but IEMOCAP still preserves sample-specific non-text evidence under the direct reader, whereas CMU-MOSEI is much closer to a text-concentrated protocol. The $K$ sweeps then add the token-interface side of the story: IEMOCAP improves when a 30B reader receives a wider and adapted evidence code; CMU-MOSEI saturates earlier, consistent with additional non-text slots having less marginal signal to expose. The contrast is important: interface changes are most informative when the released coordinates contain evidence that a token-side reader can still route.

\textbf{Class-Level Behavior.}
Both readers confuse \emph{happy} with \emph{excited} (see Section~K of the supplement). The classes share positive valence, and their distinction may depend on arousal cues that fixed utterance-level features may compress.

\textbf{What Is Being Read.}
The object is \emph{readability} of fixed evidence, not reconstruction of the original utterance stream. MLP, gated, Transformer, and bridge readers anchor what the released coordinates can support without token translation. A token backbone then adds a receiver-side question: can those coordinates be written as a compatible and routable evidence code? The MLP is not an upper bound on affective information; it provides a direct-feature baseline for comparing token readers. To compare input projections, the supplement evaluates chunk and learned-query variants with the same 30B+LoRA backbone, task head, and training budget. Their trainable parameter counts differ by less than 3\%.

\textbf{What Pretraining Contributes.}
At each hidden size, the initialization controls match the trainable modules, optimizer, and training budget. Frozen pretrained readers do not consistently outperform frozen random readers or backbone-free readouts. Pretraining supplies a token-computation prior and native scale for interfacing; the endpoint also depends on the supervised writer, pooling/readout, and routing.

\textbf{Why This Differs from Native LMM Interfaces.}
In native systems such as CLIP, Flamingo, BLIP, LLaVA, and Qwen, encoders and projectors are trained as receiver-facing components whose outputs become an input language for token computation. Fixed affective features arrive from a different training regime. The same operation, a linear projection into $d_B$, therefore has a different experimental status: it is an alignment hypothesis to be tested against coordinate-native references, compatibility diagnostics, reader adaptation, and evidence-structure stress tests.

\textbf{How Fixed-Feature LMM Results Should Be Read.}
The reporting unit should be a path rather than a single endpoint: coordinate-native references test usable feature signal, a basic token reader provides a comparison after projection, and compatibility, bandwidth, routing, and evidence-structure controls help locate the limiting interface or protocol factor. This path keeps three explanations separate: limited upstream evidence, limited token-side readability, and saturation caused by the feature protocol itself.

\textbf{\method{} as an Instrument.}
\method{} should be read as an instrumented interface family built from standard components: calibration, missing tokens, slot expansion, LoRA, and semantic heads perturb compatibility, absence semantics, bandwidth, routing, and readout. Each improvement or saturation therefore maps back to a named interface axis, but we interpret gains as sensitivity to an intervention, not unique causal identification. A flat CMU-MOSEI curve is still diagnostic: evidence-slot count alone is not the bottleneck.

The supplement compares classification heads and reports trainable parameter counts, step time, and peak~memory.

\section{Conclusion}
We studied affective recognition when downstream models receive released text, acoustic, and visual vectors rather than raw streams. In this regime, applying a token backbone is an interface test: external dense evidence must be translated into a readable token code. Coordinate-native readers separate usable feature signal from token-side translation cost.

The two datasets give complementary outcomes. IEMOCAP is the gap-reduction case: calibration aligns full-vector evidence tokens to the native embedding scale, while the 30B reader approaches the coordinate-native band with wider slots and LoRA in the uncalibrated chunked interface. On CMU-MOSEI, text-only scores are close to all-modality scores, and gains from adding token slots are less consistent. Fixed-feature LMM scores should therefore be reported as diagnostic paths: projection attaches evidence, but readability depends on compatibility, bandwidth, and routing.

\section*{Acknowledgments}
This work was supported in part by the National Key Research and Development Program of China (grant 2024YFF0729202).

\bibliography{main}

\end{document}


\setcounter{page}{10}
\appendix

\section{Appendix Overview}
\label{sec:supp_map}

This appendix presents the interface derivations, experimental protocols, and detailed results. Section~\ref{sec:additional-controls} reports the audio-training, shared-reader, adapter, and classification-head comparisons.

\begin{table}[htbp]
\centering
\begin{tabular}{@{}L{0.44\linewidth}L{0.52\linewidth}@{}}
\toprule
\textbf{Main-paper evidence} & \textbf{Supplementary detail} \\
\midrule
External-evidence interface view & residual-stream, bandwidth, routing, and missing-evidence derivations \\
Matched IEMOCAP / CMU-MOSEI results & hyperparameters, per-fold IEMOCAP rows, full bandwidth-scale grids \\
Reader coverage and cross-backbone checks & LLaVA and Llama-3.2 controls, additional direct-reader baselines \\
Evidence-structure diagnostics & complete missing-modality and feature-shuffle tables \\
Interface and bandwidth controls & projector, pooling, expansion, rank, no-backbone/random-init, and finite-gradient checks \\
Evaluation and reproducibility & data partitions, seed variability, and paired comparisons \\
\bottomrule
\end{tabular}
\caption{Where the main-paper evidence is expanded in the supplement.}
\label{tab:supp_map}
\end{table}

\section{Limitations and Scope}
\label{sec:limitations_scope}

The experiments study supervised affective recognition from fixed utterance-level features on IEMOCAP and CMU-MOSEI. They evaluate hidden-state readers on text, acoustic, and visual vectors, leaving raw-input perception and dialogue generation outside the evaluation. The direct-reader and initialization controls measure how much the supervised projection and readout can recover from these short sequences. Section~\ref{sec:additional-controls} compares interface designs across both datasets under a shared backbone and readout.

\section{Interface Rationale and Derivations}
\label{sec:interface_rationale}

The following derivations motivate four interface comparisons: calibration to the backbone's token scale, the number of slots, reader adaptation, and representations of missing modalities.

\begin{table}[htbp]
\centering
\begin{tabular}{@{}L{0.20\linewidth}L{0.27\linewidth}L{0.45\linewidth}@{}}
\toprule
\textbf{Axis} & \textbf{Interface variable} & \textbf{Experimental comparison}\\
\midrule
Compatibility & native-statistic calibration & token scale and task scores with and without calibration\\
Bandwidth & evidence slots $K$ & attention rank and task scores across slot counts\\
Routability & frozen vs. LoRA reader & scores at a fixed writer and slot count\\
Missing evidence & learned absence tokens & gradient stability and recognition compared with hard-zero masking\\
\bottomrule
\end{tabular}
\caption{Interface variables and corresponding diagnostics in \method{}.}
\label{tab:interface_predictions_supp}
\end{table}

\subsection{Residual-Stream Compatibility}

Matching the hidden dimension of a token backbone is necessary but not sufficient. In a pre-normalization block, the first update can be written schematically as
\begin{equation}
    \mathbf{H}^{1}=\mathbf{Z}+F_{\Theta}(\mathrm{LN}(\mathbf{Z})).
\end{equation}
Ignoring layer-normalization $\epsilon$ and affine terms for the purpose of scale intuition, $\mathrm{LN}(c\mathbf{Z})=\mathrm{LN}(\mathbf{Z})$ for $c>0$, while the residual path changes:
\begin{equation}
    \mathbf{H}^{1}(c\mathbf{Z})-\mathbf{H}^{1}(\mathbf{Z})
    \approx (c-1)\mathbf{Z}.
\end{equation}
Inputs with a different RMS from the native embeddings can change the balance between the residual and the update. Native-RMS calibration tests whether matching that scale changes token statistics and task performance.

\subsection{Reader-Facing Bandwidth}

Slot expansion changes the communication channel between released features and the reader; it does not recover information removed by the upstream feature extractor. For a deterministic writer $T$, the label $Y$, released evidence $\mathbf{X}$, mask $\mathbf{r}$, and token code $\mathbf{Z}=T(\mathbf{X},\mathbf{r})$ form the chain
\begin{equation}
    Y\rightarrow(\mathbf{X},\mathbf{r})\rightarrow\mathbf{Z},
\end{equation}
so the data-processing inequality gives
\begin{equation}
    I(Y;\mathbf{Z})\le I(Y;\mathbf{X},\mathbf{r}).
\end{equation}
When all modalities are present, $\mathbf{r}$ is fixed and this reduces to $I(Y;\mathbf{Z})\le I(Y;\mathbf{X})$.

\begin{proposition}[Rank-limited reader-facing interactions]
For any evidence-token matrix $\mathbf{Z}\in\mathbb{R}^{N\times d_{\text{model}}}$ and attention-head dimension $d_k$, the pre-softmax attention score matrix
\begin{equation}
    \mathbf{S}=(\mathbf{Z}\mathbf{W}_Q)(\mathbf{Z}\mathbf{W}_K)^\top
\end{equation}
satisfies
\begin{equation}
    \operatorname{rank}(\mathbf{S})\le
    \min\!\bigl(\operatorname{rank}(\mathbf{Z}\mathbf{W}_Q),
    \operatorname{rank}(\mathbf{Z}\mathbf{W}_K)\bigr)
    \le \min(N,d_k).
\end{equation}
\end{proposition}

\begin{proof}
Let $\mathbf{Q}=\mathbf{Z}\mathbf{W}_Q$ and $\mathbf{K}=\mathbf{Z}\mathbf{W}_K$. The first inequality follows from the rank inequality for matrix products:
\begin{equation}
    \operatorname{rank}(\mathbf{Q}\mathbf{K}^\top)
    \le \min(\operatorname{rank}(\mathbf{Q}),\operatorname{rank}(\mathbf{K})).
\end{equation}
Since $\operatorname{rank}(\mathbf{Z}\mathbf{W}_Q)\le\min(N,d_k)$ and the same bound holds for $\mathbf{Z}\mathbf{W}_K$, the result follows.
\end{proof}

\begin{corollary}[Effect of evidence-slot expansion]
With one evidence slot per modality, $N=3$. With expansion factor $K$, the input sequence has $N=3K$, and the pre-softmax rank bound changes from $\le\min(3,d_k)$ to $\le\min(3K,d_k)$.
\end{corollary}

The bound describes the rank available to pre-softmax pairwise interactions. We measure post-softmax effective rank separately and test the effect of additional slots on task performance with frozen and adapted readers.

\subsection{Local Routing View}

Even a compatible and wider token code may be underused by a frozen reader. Let
\begin{equation}
    f_{\Theta,\eta}(\mathbf{Z})=g_{\eta}(\mathrm{pool}(B_{\Theta}(\mathbf{Z}))).
\end{equation}
Around a local operating point,
\begin{equation}
    B_{\Theta}(\mathbf{Z}+\Delta\mathbf{Z})
    \approx B_{\Theta}(\mathbf{Z})+
    \mathbf{J}_{B_{\Theta}}(\mathbf{Z})\Delta\mathbf{Z}.
\end{equation}
The writer can change $\mathbf{Z}$ and the task head can change the decision surface, but freezing the backbone fixes its Jacobian at a given input. LoRA updates to attention projections can change this Jacobian without full fine-tuning. This motivates matched frozen-vs-LoRA controls at the same interface width and calibration.

\subsection{Missing-Evidence Semantics}

Zero is a valid value in a standardized feature space. A learned absence token gives the reader a distinct representation for an unavailable or masked modality. We compare these representations using modality masking and gradient stability measurements.

\section{Cross-Backbone Validation}
\label{sec:cross_backbone}

We compare feature-to-token interfaces on LLaVA-1.5-7B and Llama-3.2-11B-Vision using the same fixed features as the Qwen readers. We train the interface with a frozen backbone, except in the LoRA setting.

\begin{table}[htbp]
\centering
\noindent\textbf{IEMOCAP transfer checks.}\par\smallskip
\begin{tabular}{lc}
\toprule
\textbf{Model / setting} & \textbf{Acc / Macro-F1} \\
\midrule
MLP reference & \IemocapMlpBaselineAcc{} / \IemocapMlpBaselineFOne{}\\
LLaVA-1.5-7B \method{} $K=4$ + RMS & \IemocapLlavaTealKFourNativeRmsAcc{} / \IemocapLlavaTealKFourNativeRmsFOne{}\\
LLaVA-1.5-7B \method{} $K=4$ + RMS + LoRA & \IemocapLlavaTealKFourNativeRmsLoraAcc{} / \IemocapLlavaTealKFourNativeRmsLoraFOne{}\\
Llama-3.2-Vision $K=1$ & \IemocapLlamaThreeTwoVisionKOneAcc{} / \IemocapLlamaThreeTwoVisionKOneFOne{}\\
Llama-3.2-Vision $K=1$ + RMS & \IemocapLlamaThreeTwoVisionKOneNativeRmsAcc{} / \IemocapLlamaThreeTwoVisionKOneNativeRmsFOne{}\\
Llama-3.2-Vision \method{} $K=4$ + RMS & \IemocapLlamaThreeTwoVisionTealKFourNativeRmsAcc{} / \IemocapLlamaThreeTwoVisionTealKFourNativeRmsFOne{}\\
\bottomrule
\end{tabular}
\smallskip

\noindent\textbf{CMU-MOSEI transfer checks.}\par\smallskip
\begin{tabular}{lc}
\toprule
\textbf{Model / setting} & \textbf{Acc-2 / Macro-F1} \\
\midrule
MLP reference & \MoseiMlpAllModalitiesAccTwo{} / \MoseiMlpAllModalitiesFOne{}\\
Llama-3.2-Vision $K=1$ & \MoseiLlamaThreeTwoVisionKOneAccTwo{} / \MoseiLlamaThreeTwoVisionKOneFOne{}\\
Llama-3.2-Vision $K=1$ + RMS & \MoseiLlamaThreeTwoVisionKOneNativeRmsAccTwo{} / \MoseiLlamaThreeTwoVisionKOneNativeRmsFOne{}\\
Llama-3.2-Vision \method{} $K=4$ + RMS & \MoseiLlamaThreeTwoVisionTealKFourNativeRmsAccTwo{} / \MoseiLlamaThreeTwoVisionTealKFourNativeRmsFOne{}\\
\bottomrule
\end{tabular}
\caption{Cross-backbone validation under the same fixed-feature protocol.}
\label{tab:cross_backbone_validation}
\end{table}

Table~\ref{tab:cross_backbone_validation} shows that the effects of calibration and expansion vary with the backbone and dataset.

\section{Results Under Published Protocols}
\label{sec:literature_context_supp}

Table~\ref{tab:literature_context_supp} summarizes published results on IEMOCAP and CMU-MOSEI. The studies use their own data splits, feature extraction, label sets, and modality settings; the matched comparisons in this work hold the input features and evaluation protocol fixed.

\begin{table}[htbp]
\centering
\small
\setlength{\tabcolsep}{3pt}
\begin{tabular}{@{}L{0.20\linewidth}L{0.42\linewidth}cc@{}}
\toprule
\textbf{Method} & \textbf{Protocol} & \textbf{Acc.} & \textbf{F1}\\
\midrule
SDR-GNN~\cite{fu2025sdrgnn} & IEMOCAP: 6-way complete modalities; CMU-MOSEI: complete modalities & 61.30 / 87.30 & 61.20 / 87.40\\
FedDISC~\cite{qiu2025feddisc} & IEMOCAP: 6-way complete modalities; CMU-MOSEI: complete modalities & 64.30 / 86.80 & 64.70 / 86.40\\
MFFE~\cite{wulamu2025mffe} & IEMOCAP: feature-level fusion split; CMU-MOSEI: emotion-label protocol & 85.60 / 72.20 & 60.80 / 45.60\\
CaM-HG~\cite{yang2026camhg} & IEMOCAP: 6-way complete modalities; CMU-MOSEI: complete modalities & 63.50 / 88.00 & 63.70 / 87.90\\
\bottomrule
\end{tabular}
\caption{Recent source-protocol context. Rows use source-paper protocols and are not matched comparisons with our fixed-feature setting.}
\label{tab:literature_context_supp}
\end{table}

\section{Features and Model Configurations}
\label{sec:implementation}

\subsection{Feature Sources and Preprocessing}
All readers use the same utterance-level features within each dataset. For IEMOCAP, each 1024-dimensional text vector averages the first-token representations from the final four layers of RoBERTa-large~\cite{liu2019roberta}, fine-tuned on IEMOCAP emotion classification for COSMIC~\cite{ghosal2020cosmic}. The acoustic and visual vectors correspond to the MMGCN feature release~\cite{hu2021mmgcn}: 1582-dimensional openSMILE IS10 descriptors and 342-dimensional facial-expression features from a DenseNet pretrained on FER+, respectively. We align features with labels by dialog and utterance for the 5,881 utterances used here. The versioned SDT-format feature collection provides a reference for reconstructing these inputs~\cite{neffow2025iemocap}.

For CMU-MOSEI, we use the aligned text, acoustic, and visual representations from MISA~\cite{hazarika2020misa}, with 300, 74, and 35 dimensions, respectively. We standardize features using statistics from the training partition only.

\subsection{Hyperparameter Summary}

Tables~\ref{tab:hyperparams_iemocap} and~\ref{tab:hyperparams_mosei} summarize baseline settings. Table~\ref{tab:teal-training} gives the training budgets for the \method{} configurations used in the main comparisons.

\begin{table}[htbp]
\centering
\resizebox{\linewidth}{!}{
\begin{tabular}{lccccccc}
\toprule
\textbf{Setting} & \textbf{LR} & \textbf{WD} & \textbf{Batch} & \textbf{Epochs} & \textbf{Patience} & \textbf{Dropout} & \textbf{Hidden} \\
\midrule
MLP-EMO & 2e-4 & 1e-5 & 32 & 50 & 10 & 0.3 & 256 \\
MulT-like & 2e-4 & 1e-5 & 32 & 50 & 10 & 0.2 & 256 \\
Qwen-token 3B & 2e-4 & 1e-5 & 32 & 50 & 10 & 0.3 & 2048$^\dagger$ \\
Qwen-token 7B & 2e-4 & 1e-5 & 32 & 50 & 10 & 0.3 & 3584$^\dagger$ \\
Qwen-token 30B & 2e-4 & 1e-5 & 32 & 100 & 15 & 0.3 & 2048$^\dagger$ \\
LLaVA-1.5-7B & 2e-4 & 1e-5 & 32 & 50 & 10 & 0.3 & 4096$^\dagger$ \\
\bottomrule
\end{tabular}
}
\vspace{2pt}
{\small $^\dagger$ The projectors and task head use the hidden dimension of the frozen backbone.}
\caption{IEMOCAP baseline settings. The classification loss is weighted cross-entropy with class balancing.}
\label{tab:hyperparams_iemocap}
\end{table}

\begin{table}[htbp]
\centering
\resizebox{\linewidth}{!}{
\begin{tabular}{lcccccccc}
\toprule
\textbf{Setting} & \textbf{LR} & \textbf{WD} & \textbf{Batch} & \textbf{Epochs} & \textbf{Patience} & \textbf{Dropout} & \textbf{Hidden} & \textbf{Seeds} \\
\midrule
MLP-EMO & 2e-4 & 1e-5 & 128 & 80 & 10 & 0.2 & 256 & 42,43,44 \\
Qwen-token 3B & 2e-4 & 1e-5 & 24 & 20 & 4 & 0.3 & 2048$^\dagger$ & 42 \\
Qwen-token 7B & 2e-4 & 1e-5 & 24 & 20 & 4 & 0.3 & 3584$^\dagger$ & 42 \\
Qwen-token 30B & 2e-4 & 1e-5 & 8 & 20 & 4 & 0.3 & 2048$^\dagger$ & 42 \\
\bottomrule
\end{tabular}
}
\caption{CMU-MOSEI baseline settings.}
\label{tab:hyperparams_mosei}
\end{table}

\subsection{TEAL Hyperparameters}

The 3B and 7B \method{} readers use Qwen2.5-Omni; the 30B reader uses Qwen3-Omni-30B-A3B-Instruct. Expansion writes $K$ tokens per modality, giving $3K$ tokens. LoRA uses rank~8, $\alpha=16$, and dropout~0.05 on the query and value projections.

\begin{table}[htbp]
\centering
\begin{tabular}{@{}p{0.32\linewidth}p{0.40\linewidth}cc@{}}
\toprule
Configuration & Main-paper results & Epochs & Patience \\
\midrule
IEMOCAP full vector & Table~1 (\method{} 3B/7B), Table~6 & 50 & 8 \\
IEMOCAP chunks, frozen 3B/7B & Table~8 & 50 & 10 \\
IEMOCAP chunks, frozen 30B & Table~1 (30B $K=5$), Table~8 & 30 & 5 \\
IEMOCAP chunks, 30B+LoRA & Table~1 (30B $K=5$+LoRA), Table~8 & 50 & 15 \\
CMU-MOSEI full vector & \method{} full-vector regression & 30 & 5 \\
\bottomrule
\end{tabular}
\caption{Epoch caps and early-stopping patience by configuration.}
\label{tab:teal-training}
\end{table}

To test phrase-centered initialization, we add the projected feature residual to the mean embedding of a short modality phrase (``text evidence'', ``audio evidence'', or ``visual evidence''). At $K\!=\!4$ on IEMOCAP, native-RMS gives $64.56{\pm}1.98/63.31{\pm}1.39$ in accuracy/Macro-F1 (\%), compared with $64.52{\pm}2.05/63.00{\pm}1.93$ with anchors. With LoRA, the scores are $63.10{\pm}1.40/61.93{\pm}1.38$ and $62.43{\pm}1.53/61.29{\pm}1.21$, respectively. Anchors give no improvement over calibration alone in these comparisons.

\subsection{Projector and Head Architecture}

In the direct three-token classifiers, the trainable components consist of:
\begin{itemize}
    \item \textbf{Modality projectors}: Three independent text/audio/visual projectors map $d_{\text{feat}}$ to $d_{\text{hidden}}$ with a linear layer, ReLU, and dropout 0.3. Their outputs are stacked to form a 3-token sequence.
    \item \textbf{Classification head}: A two-layer MLP maps $d_{\text{hidden}}$ to 512 and then to $C$ classes, with ReLU and dropout 0.3 between layers.
\end{itemize}
The frozen backbone receives the projected embeddings, and the classification head operates on the mean-pooled last hidden state.

The full-vector \method{} configurations project each entire modality vector into $K$ slots and group the tokens by modality. The IEMOCAP classifiers use learned-query pooling, a label-prototype semantic head, and an auxiliary MLP, with modality dropout of 0.2 during training. Native-RMS calibration is used in the RMS-labelled rows, and the first two rows of main-paper Table~6 use no learned missing tokens. The full-vector CMU-MOSEI regressor uses query pooling with no RMS calibration. The chunk-wise configurations instead project separate chunks, interleave the modalities by slot, and use mean pooling and an MLP. These configurations use no native-RMS calibration, learned missing tokens, or training modality dropout.

MLP-EMO projects each modality to 256 dimensions with a linear layer and ReLU. A two-layer classifier maps the concatenated 768-dimensional representation to $C$ classes, with 256 hidden units, ReLU, and dropout of 0.3.

For MulT-like, each modality is projected to dimension 256, then processed through 6-way pairwise cross-attention (4 heads, dropout 0.2) with LayerNorm residual connections, followed by the same classifier structure.

\section{Per-Fold Detailed Results}
\label{sec:perfold}

For the main IEMOCAP comparisons, each fold contains 80 training and 40 validation dialogs. We select the epoch with the highest Macro-F1 on that validation fold and report accuracy and Macro-F1 on the same fold. We select configurations, including $K$ and MLP width, by mean Macro-F1 across the three validation folds. Tables~\ref{tab:perfold_baseline} and~\ref{tab:perfold_teal} report these validation scores by fold.

\begin{table}[htbp]
\centering
\resizebox{\linewidth}{!}{
\begin{tabular}{l|cc|cc|cc|cc}
\toprule
& \multicolumn{2}{c|}{\textbf{Fold 0}} & \multicolumn{2}{c|}{\textbf{Fold 1}} & \multicolumn{2}{c|}{\textbf{Fold 2}} & \multicolumn{2}{c}{\textbf{Mean$\pm$Std}} \\
\textbf{Model} & Acc & F1 & Acc & F1 & Acc & F1 & Acc & F1 \\
\midrule
MLP-EMO & 67.74 & 66.07 & 62.26 & 61.69 & 67.04 & 65.20 & 65.68$\pm$2.43 & 64.32$\pm$1.89 \\
MulT-like & 67.31 & 65.88 & 62.56 & 61.32 & 65.25 & 63.96 & 65.04$\pm$1.95 & 63.72$\pm$1.87 \\
\midrule
Qwen-token 3B & 60.06 & 59.24 & 60.43 & 59.71 & 63.97 & 62.02 & 61.49$\pm$1.76 & 60.32$\pm$1.21 \\
Qwen-token 7B & 62.85 & 62.21 & 58.95 & 59.01 & 62.33 & 61.13 & 61.38$\pm$1.73 & 60.78$\pm$1.33 \\
Qwen-token 30B & 66.95 & 65.13 & 62.01 & 61.32 & 65.35 & 64.33 & 64.77$\pm$2.06 & 63.59$\pm$1.64 \\
\midrule
LLaVA-1.5-7B (direct) & 9.51 & 2.90 & 9.97 & 3.02 & 62.43 & 59.04 & 27.30$\pm$24.84 & 21.65$\pm$26.44 \\
\bottomrule
\end{tabular}
}
\caption{Per-fold results on IEMOCAP (3-fold dialog-level CV). Acc / F1 (\%).}
\label{tab:perfold_baseline}
\end{table}

\begin{table}[htbp]
\centering
\resizebox{\linewidth}{!}{
\begin{tabular}{l|cc|cc|cc|cc}
\toprule
& \multicolumn{2}{c|}{\textbf{Fold 0}} & \multicolumn{2}{c|}{\textbf{Fold 1}} & \multicolumn{2}{c|}{\textbf{Fold 2}} & \multicolumn{2}{c}{\textbf{Mean$\pm$Std}} \\
\textbf{Setting} & Acc & F1 & Acc & F1 & Acc & F1 & Acc & F1 \\
\midrule
\multicolumn{9}{l}{\textit{LoRA only ($K\!=\!1$)}} \\
\quad 3B & 62.90 & 61.89 & 59.79 & 58.93 & 63.40 & 62.10 & 62.03$\pm$1.60 & 60.97$\pm$1.45 \\
\quad 7B & 62.59 & 61.09 & 61.96 & 60.78 & 61.92 & 60.24 & 62.16$\pm$0.30 & 60.70$\pm$0.35 \\
\quad 30B & 66.16 & 64.05 & 62.65 & 61.96 & 66.38 & 65.02 & 65.06$\pm$1.71 & 63.67$\pm$1.27 \\
\midrule
\multicolumn{9}{l}{\textit{TEAL ($K\!=\!5$)}} \\
\quad 3B & 65.21 & 63.89 & 61.86 & 60.76 & 64.02 & 62.63 & 63.70$\pm$1.39 & 62.43$\pm$1.29 \\
\quad 7B & 65.16 & 63.50 & 61.96 & 60.59 & 65.04 & 63.92 & 64.06$\pm$1.48 & 62.67$\pm$1.48 \\
\quad 30B & 67.79 & 66.74 & 63.05 & 62.04 & 67.09 & 66.31 & 65.98$\pm$2.09 & 65.03$\pm$2.12 \\
\midrule
\multicolumn{9}{l}{\textit{30B expansion-plus-LoRA intermediate widths}} \\
\quad $K\!=\!2$ & 66.95 & 64.12 & 62.46 & 61.80 & 65.61 & 65.20 & 65.00$\pm$1.88 & 63.71$\pm$1.42 \\
\quad $K\!=\!4$ & 66.11 & 65.29 & 62.36 & 61.40 & 66.07 & 64.71 & 64.84$\pm$1.76 & 63.80$\pm$1.72 \\
\bottomrule
\end{tabular}
}
\caption{Per-fold results for LoRA and TEAL on IEMOCAP. Acc / F1 (\%).}
\label{tab:perfold_teal}
\end{table}

\section{Epochs at Peak Validation Performance}
\label{sec:convergence}

MLP-EMO reaches peak validation performance within about 15 epochs. The 30B reader peaks at epoch 5 on average, versus 14 for 3B and 11 for 7B (Table~\ref{tab:convergence}). Its direct-reader training uses a cap of 100 epochs and patience of 15.

\begin{table}[htbp]
\centering
\begin{tabular}{lccc|c}
\toprule
\textbf{Model} & \textbf{Fold 0} & \textbf{Fold 1} & \textbf{Fold 2} & \textbf{Avg} \\
\midrule
Qwen-token 3B & 3 & 23 & 16 & 14.0 \\
Qwen-token 7B & 5 & 12 & 16 & 11.0 \\
Qwen-token 30B & 3 & 3 & 9 & 5.0 \\
\bottomrule
\end{tabular}
\caption{Epoch of peak validation performance by IEMOCAP fold.}
\label{tab:convergence}
\end{table}

\section{Effective Rank Across Scales}
\label{sec:effrank_detail}

Table~\ref{tab:effrank_detail} compares post-softmax attention at one and five slots per modality, using untrained projectors and 64 validation utterances. It reports effective rank at the first, middle, and last layers and across layers.

\begin{table}[htbp]
\centering
\resizebox{\linewidth}{!}{
\begin{tabular}{ll|cccc|ccc}
\toprule
& & \multicolumn{4}{c|}{\textbf{Effective Rank}} & \multicolumn{3}{c}{\textbf{Attention Entropy}} \\
\textbf{Model} & $K$ & First & Mid & Last & Mean$\pm$Std & Entropy & Max & Ratio \\
\midrule
\multirow{2}{*}{3B (36 layers)} & 1 & 2.582 & 1.894 & 2.619 & 1.960$\pm$0.620 & 0.358 & 1.099 & 0.326 \\
 & 5 & 12.079 & 7.796 & 11.001 & 7.336$\pm$3.957 & 1.032 & 2.708 & 0.381 \\
\midrule
\multirow{2}{*}{7B (28 layers)} & 1 & 2.317 & 2.149 & 2.478 & 2.279$\pm$0.388 & 0.499 & 1.099 & 0.454 \\
 & 5 & 9.805 & 7.382 & 8.604 & 8.547$\pm$2.609 & 1.520 & 2.708 & 0.561 \\
\midrule
\multirow{2}{*}{30B (48 layers)} & 1 & 2.384 & 2.767 & 2.829 & 2.673$\pm$0.428 & 0.283 & 1.099 & 0.257 \\
 & 5 & 9.153 & 11.620 & 12.426 & 11.173$\pm$2.568 & 1.002 & 2.708 & 0.370 \\
\bottomrule
\end{tabular}
}
\caption{Post-softmax attention rank and entropy. Effective rank is $\exp(H(\boldsymbol{\sigma}))$, with $H$ the entropy of the normalized singular values $\boldsymbol{\sigma}$. The entropy ratio is mean attention entropy divided by $\log N$.}
\label{tab:effrank_detail}
\end{table}

Effective rank increases at all three scales, with the largest increase for 30B (4.18$\times$). Entropy ratios remain below 0.6, indicating nonuniform attention after expansion. To compare modality representations, we average the final hidden states within each modality and compute the mean pairwise cosine similarity. Similarity rises from 0.54--0.79 at $K\!=\!1$ to 0.92--0.97 at $K\!=\!5$, even as attention rank increases.

\section{Computational Cost Comparison}
\label{sec:compute}

Table~\ref{tab:compute} compares accuracy and training resources. We count trainable parameters on the forward path: feature projectors, task readout, and LoRA adapters where used. GPU runs use one NVIDIA A800-SXM4-80GB accelerator unless otherwise specified.

\begin{table}[htbp]
\centering
\resizebox{\linewidth}{!}{
\begin{tabular}{llrrl}
\toprule
\textbf{Model} & \textbf{Token backbone} & \textbf{Trainable Params} & \textbf{IEMOCAP Acc (\%)} & \textbf{Notes} \\
\midrule
MLP-EMO & no token reader & 0.95M & 65.68 & CPU-trainable \\
MulT-like & no token reader & 2.53M & 65.04 & CPU-trainable \\
\midrule
Qwen-token 3B & 3.0B & 7.10M & 61.49 & 1$\times$A800-80GB, ${\sim}$12 GB \\
Qwen-token 7B & 7.6B & 12.41M & 61.38 & 1$\times$A800-80GB, ${\sim}$20 GB \\
Qwen-token 30B & 30.5B & 7.10M & 64.77 & 1$\times$A800-80GB, ${\sim}$60 GB \\
LLaVA-1.5-7B (direct) & 6.7B & 14.19M & 27.30 & 1$\times$A800-80GB, ${\sim}$18 GB \\
\midrule
TEAL-3B chunks ($K\!=\!5$) + LoRA & 3.0B & 8.98M & 63.70 & LoRA: 1.84M \\
TEAL-7B chunks ($K\!=\!5$) + LoRA & 7.6B & 15.01M & 64.06 & LoRA: 2.52M \\
TEAL-30B chunks ($K\!=\!5$) + LoRA & 30.5B & 10.48M & 65.98 & LoRA: 3.34M \\
\bottomrule
\end{tabular}
}
\caption{Computational cost comparison on IEMOCAP.}
\label{tab:compute}
\end{table}

MLP-EMO is competitive in accuracy with under one million trainable parameters and can be trained on a CPU. The 30B reader with expansion and LoRA reaches similar accuracy with 10.48 million trainable parameters; Section~\ref{sec:training-cost} reports its step time and memory use.

\section{Confusion Matrix Analysis}
\label{sec:confusion}

Tables~\ref{tab:cm_mlp}--\ref{tab:cm_7b} pool predictions across the three IEMOCAP validation folds for the MLP-EMO used in the paired comparison (Table~\ref{tab:protocol_checks}) and the direct Qwen-token 3B and 7B readers. The class order is happy, sad, neutral, angry, excited, and frustrated.

\begin{figure}[htbp]
\centering
\includegraphics[width=3.3125in]{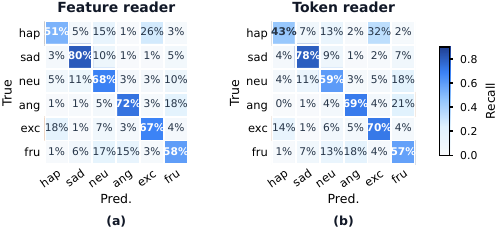}
\caption{IEMOCAP row-normalized confusion matrices for MLP-EMO and the 30B token reader with native-RMS calibration and $K=4$.}
\label{fig:confusion}
\end{figure}

\begin{table}[ht]
\centering
\small
\begin{tabular}{l|rrrrrr}
\toprule
 & \textbf{hap} & \textbf{sad} & \textbf{neu} & \textbf{ang} & \textbf{exc} & \textbf{fru} \\
\midrule
\textbf{happy}       & \textbf{273} & 26  & 80  & 5   & 141 & 14  \\
\textbf{sad}         & 27  & \textbf{726} & 94  & 5   & 9   & 49  \\
\textbf{neutral}     & 66  & 134 & \textbf{851} & 36  & 39  & 132 \\
\textbf{angry}       & 9   & 11  & 44  & \textbf{662} & 23  & 170 \\
\textbf{excited}     & 136 & 5   & 55  & 26  & \textbf{512} & 29  \\
\textbf{frustrated}  & 22  & 96  & 247 & 222 & 39  & \textbf{866} \\
\bottomrule
\end{tabular}
\caption{Aggregated confusion matrix for \textbf{MLP-EMO} on IEMOCAP (3-fold sum). Rows = true, columns = predicted.}
\label{tab:cm_mlp}
\end{table}

\begin{table}[ht]
\centering
\small
\begin{tabular}{l|rrrrrr}
\toprule
 & \textbf{hap} & \textbf{sad} & \textbf{neu} & \textbf{ang} & \textbf{exc} & \textbf{fru} \\
\midrule
\textbf{happy}       & \textbf{292} & 24  & 65  & 8   & 128 & 22  \\
\textbf{sad}         & 38  & \textbf{709} & 74  & 5   & 9   & 75  \\
\textbf{neutral}     & 89  & 131 & \textbf{730} & 43  & 43  & 222 \\
\textbf{angry}       & 13  & 12  & 46  & \textbf{560} & 31  & 257 \\
\textbf{excited}     & 197 & 9   & 55  & 30  & \textbf{432} & 40  \\
\textbf{frustrated}  & 22  & 92  & 224 & 222 & 38  & \textbf{894} \\
\bottomrule
\end{tabular}
\caption{Aggregated confusion matrix for \textbf{Qwen-token 3B} on IEMOCAP (3-fold sum).}
\label{tab:cm_3b}
\end{table}

\begin{table}[ht]
\centering
\small
\begin{tabular}{l|rrrrrr}
\toprule
 & \textbf{hap} & \textbf{sad} & \textbf{neu} & \textbf{ang} & \textbf{exc} & \textbf{fru} \\
\midrule
\textbf{happy}       & \textbf{328} & 24  & 62  & 8   & 100 & 17  \\
\textbf{sad}         & 39  & \textbf{686} & 91  & 7   & 4   & 83  \\
\textbf{neutral}     & 89  & 132 & \textbf{766} & 40  & 32  & 199 \\
\textbf{angry}       & 7   & 18  & 55  & \textbf{615} & 29  & 195 \\
\textbf{excited}     & 203 & 10  & 56  & 28  & \textbf{434} & 32  \\
\textbf{frustrated}  & 29  & 140 & 249 & 249 & 40  & \textbf{785} \\
\bottomrule
\end{tabular}
\caption{Aggregated confusion matrix for \textbf{Qwen-token 7B} on IEMOCAP (3-fold sum).}
\label{tab:cm_7b}
\end{table}

\paragraph{Analysis.}
The matrices identify which confusions persist across readers and which change with model size:

\begin{itemize}
\item \textbf{Frustrated $\leftrightarrow$ angry confusion.} All models show substantial bidirectional confusion between \emph{frustrated} and \emph{angry}. MLP-EMO misclassifies 170 angry samples as frustrated and 222 frustrated samples as angry; Qwen-token 3B has 257 and 222 such errors, respectively.

\item \textbf{Happy $\leftrightarrow$ excited confusion.} The most persistent positive-class error is confusion between \emph{happy} and \emph{excited}. MLP-EMO misclassifies 141 happy samples as excited and 136 excited samples as happy; Qwen-token 7B misclassifies 203 excited samples as happy. Excited recall changes little from 3B to 7B (56.6\% to 56.9\%).

\item \textbf{Class-specific effects of scale.} From 3B to 7B, recall rises for \emph{happy} (54.2\% to 60.9\%), \emph{neutral} (58.0\% to 60.9\%), and \emph{angry} (60.9\% to 66.9\%), but falls for \emph{sad} (77.9\% to 75.4\%) and \emph{frustrated} (59.9\% to 52.6\%).

\item \textbf{Sad recall.} MLP-EMO achieves 79.8\% recall on \emph{sad}, compared with 77.9\% for Qwen-token 3B and 75.4\% for Qwen-token 7B. The direct $N=3$ 30B reader has 80.5\% recall; the 30B native-RMS $K=4$ reader in Figure~\ref{fig:confusion} has 78.46\% recall.
\end{itemize}

\section{Additional Fusion Baselines}
\label{sec:baselines}

We compare four feature-space fusion designs with MLP-EMO using the same three-fold dialog-level protocol (Table~\ref{tab:baselines}).

\begin{table}[htbp]
\centering
\begin{tabular}{llc}
\toprule
\textbf{ID} & \textbf{Method} & \textbf{Acc (\%)} \\
\midrule
B1 & Small-Tx ($L{=}2$) & 64.54$\pm$1.64 \\
B1 & Small-Tx ($L{=}4$) & 64.41$\pm$1.44 \\
B1 & Small-Tx ($L{=}6$) & 64.56$\pm$1.66 \\
B2 & Gated (Arevalo'17) & 64.75$\pm$1.49 \\
B3 & TFN-lite (Zadeh'17) & 65.00$\pm$1.98 \\
B4 & Late fusion & 62.39$\pm$1.32 \\
\midrule
& MLP-EMO & \textbf{65.68$\pm$2.43} \\
& MulT-like & 65.04$\pm$1.95 \\
\bottomrule
\end{tabular}
\caption{Additional fusion baselines on IEMOCAP (3-fold CV), reporting accuracy. All use the same pre-extracted features and training protocol as MLP-EMO.}
\label{tab:baselines}
\end{table}

None of the four alternatives surpasses MLP-EMO in this comparison. The tested Small Transformer depths give similar accuracies, from 64.41\% to 64.56\%.

\section{Seed Variability}
\label{sec:multiseed}

We train MLP-EMO with five seeds on each of the three IEMOCAP folds (Table~\ref{tab:multiseed}).

\begin{table}[htbp]
\centering
\begin{tabular}{lc}
\toprule
\textbf{Seed} & \textbf{Acc (\%)} \\
\midrule
42   & 66.02 \\
123  & 65.59 \\
2024 & 66.16 \\
7    & 65.70 \\
1337 & 66.36 \\
\midrule
Mean$\pm$Std & 65.97$\pm$0.28 \\
\bottomrule
\end{tabular}
\caption{MLP-EMO 5-seed reproducibility on IEMOCAP (3-fold CV), reporting fold-averaged accuracy per seed.}
\label{tab:multiseed}
\end{table}

Fold-averaged accuracy has a standard deviation of 0.28 percentage points across the five seeds. Accuracy varies more across folds than across these seed means.

\section{MLP Hidden-Dimension Sweep}
\label{sec:mlp_hidden_sweep}

We vary the hidden width of MLP-EMO from 64 to 1024 to measure its effect on the direct-reader reference.

\begin{table}[htbp]
\centering
\begin{tabular}{lccccc}
\toprule
\textbf{Hidden} & 64 & 128 & 256 & 512 & 1024\\
\textbf{Params} & 0.20M & 0.43M & 0.95M & 2.30M & 6.17M\\
\midrule
Acc. & 66.48 & 66.08 & 66.48 & 65.48 & 64.89\\
Macro-F1 & 65.32 & 64.61 & 65.22 & 64.36 & 63.99\\
\bottomrule
\end{tabular}
\caption{MLP-EMO hidden-dimension ablation on IEMOCAP. The direct feature-space reader is stable across a $30{\times}$ parameter span.}
\label{tab:mlp_hidden_supp}
\end{table}

Across the tested widths, performance varies little and does not improve at the largest widths.

\section{Projector Capacity and Pooling}
\label{sec:projector_pooling}

\paragraph{Projector capacity.} We vary the projector hidden width from 128 to 2048 with a frozen Qwen-token 7B reader, spanning a $16\times$ range in projector parameter count (Table~\ref{tab:projector}).

\begin{table}[htbp]
\centering
\begin{tabular}{lccccc}
\toprule
\textbf{Projector width} & 128 & 256 & 512 & 1024 & 2048\\
\textbf{Projector params} & 1.76M & 3.52M & 7.03M & 14.04M & 28.07M\\
\midrule
Acc. & $63.93{\pm}1.21$ & $64.09{\pm}1.68$ & $63.63{\pm}1.42$ & $61.70{\pm}1.19$ & $61.50{\pm}2.64$\\
Macro-F1 & $62.88{\pm}1.40$ & $62.51{\pm}1.80$ & $62.27{\pm}1.41$ & $60.37{\pm}0.97$ & $60.39{\pm}2.80$\\
\bottomrule
\end{tabular}
\caption{Projector capacity sweep on frozen Qwen-token 7B (3-fold CV).}
\label{tab:projector}
\end{table}

Among the tested widths, mean Macro-F1 was highest at 128 (62.88\%), below the tuned MLP.

\paragraph{Pooling.} We compare three ways to aggregate the final hidden states of the frozen 7B reader (Table~\ref{tab:pooling}).

\begin{table}[htbp]
\centering
\begin{tabular}{lcc}
\toprule
\textbf{Pooling} & \textbf{Acc (\%)} & \textbf{F1 (\%)} \\
\midrule
Mean pooling & $61.60{\pm}2.09$ & $60.29{\pm}1.88$\\
Last token & $58.65{\pm}1.28$ & $57.53{\pm}1.26$\\
Learned-query attention & $60.97{\pm}0.49$ & $59.36{\pm}0.92$\\
\bottomrule
\end{tabular}
\caption{Pooling ablation on frozen Qwen-token 7B (3-fold CV).}
\label{tab:pooling}
\end{table}

Mean pooling gives the highest accuracy and Macro-F1.

\section{Modality Dimensions and Attribution}
\label{sec:attribution}

\paragraph{Per-dimension attribution.} We divide each modality's gradient-times-input attribution by its input dimension $d_m$. We compute modality shares per utterance, then average over the validation predictions (Table~\ref{tab:perdim}).

\begin{table}[htbp]
\centering
\begin{tabular}{lccc}
\toprule
& \textbf{Text} & \textbf{Audio} & \textbf{Visual} \\
\midrule
Raw attribution share & 40.87\% & 41.89\% & 17.25\% \\
Per-dim attribution & 34.37\% & 23.50\% & \textbf{42.13\%} \\
Input dim $d_m$ & 1024 & 1582 & 342 \\
\bottomrule
\end{tabular}
\caption{MLP-EMO attribution shares before and after dimension normalization, averaged across 5,881 utterances from the three validation folds.}
\label{tab:perdim}
\end{table}

Text and audio have the largest raw attribution shares. Visual features have the largest share after normalizing by the number of dimensions.

\paragraph{Common projection width.} We vary the shared output width of the three modality projectors in an MLP with layer normalization and two hidden fusion layers (Table~\ref{tab:samedim}).

\begin{table}[htbp]
\centering
\begin{tabular}{lcc}
\toprule
$D_{\text{common}}$ & \textbf{Acc (\%)} & \textbf{F1 (\%)} \\
\midrule
128  & $64.99{\pm}1.44$ & $64.18{\pm}1.47$ \\
256  & $65.86{\pm}1.61$ & $64.76{\pm}1.47$ \\
512  & $64.77{\pm}1.49$ & $63.80{\pm}1.26$ \\
1024 & $65.23{\pm}1.65$ & $64.03{\pm}1.72$ \\
\midrule
MLP-EMO (5 seeds) & 65.97$\pm$1.59 & 64.76$\pm$1.31 \\
\bottomrule
\end{tabular}
\caption{MLP performance across common projection widths (3-fold CV).}
\label{tab:samedim}
\end{table}

All four widths are within 1.2 points of MLP-EMO on both metrics.

\section{Backbone Initialization and Direct Readout}
\label{sec:randinit}

At each hidden size, we compare a frozen pretrained reader, a frozen randomized reader of the same Qwen-Omni architecture, and a readout without a backbone. The latter mean-pools the same three projected tokens before classification. For the randomized reader, we draw the linear and embedding weights from a zero-mean Gaussian with standard deviation 0.02 and retain the pretrained RMSNorm scales. The comparisons share the IEMOCAP dialog folds, input standardization, class weights, and training budget.

Within each hidden size, the three settings train the same modules with the same optimizer: 7,095,814 parameters at hidden size 2048 and 12,414,982 at hidden size 3584.

\begin{table}[htbp]
\centering
\begin{tabular}{llcc}
\toprule
\textbf{Reader} & \textbf{Setting} & \textbf{Acc (\%)} & \textbf{F1 (\%)} \\
\midrule
No backbone & hidden 2048 & 65.41$\pm$2.38 & 64.14$\pm$1.81 \\
No backbone & hidden 3584 & 65.25$\pm$1.85 & 64.46$\pm$1.24 \\
\midrule
Frozen 3B & random init & 64.08$\pm$1.08 & 62.92$\pm$1.17 \\
Frozen 3B & pretrained & 61.40$\pm$2.47 & 60.60$\pm$2.30 \\
\midrule
Frozen 7B & random init & 64.77$\pm$1.90 & 63.92$\pm$2.02 \\
Frozen 7B & pretrained & 61.44$\pm$1.29 & 60.48$\pm$1.31 \\
\bottomrule
\end{tabular}
\caption{No-backbone, random-init, and pretrained-frozen controls (IEMOCAP 3-fold CV).}
\label{tab:randinit}
\end{table}

At both widths, the random reader and the model without a backbone score above the frozen pretrained reader. Supervised projection and readout alone attain the highest Macro-F1 in these matched comparisons.

\section{Evidence-Slot Expansion Alternatives}
\label{sec:expansion_alt}

With a frozen 7B reader, we first compare three $K{=}5$ writers with similar projector parameter counts (Table~\ref{tab:expansion_alt}). We then vary $K$ while reusing one full-vector projection per modality, changing the slot count and the corresponding slot embeddings (Table~\ref{tab:shared_projector_k}).

\begin{table}[htbp]
\centering
\begin{tabular}{lccc}
\toprule
\textbf{Strategy} & \textbf{Acc (\%)} & \textbf{Macro-F1 (\%)} & \textbf{Params (M)} \\
\midrule
Chunk (default) & 62.91$\pm$2.08 & 61.82$\pm$2.09 & 10.64 \\
Replicate & 59.70$\pm$1.36 & 58.51$\pm$1.62 & 10.58 \\
Shared proj + pos emb & 60.57$\pm$1.98 & 60.03$\pm$1.77 & 10.63 \\
\bottomrule
\end{tabular}
\caption{Expansion strategy comparison ($K{=}5$, frozen 7B, matched capacity).}
\label{tab:expansion_alt}
\end{table}

\begin{table}[htbp]
\centering
\begin{tabular}{lcccc}
\toprule
\textbf{$K$} & \textbf{Slots} & \textbf{Params (M)} & \textbf{Acc (\%)} & \textbf{Macro-F1 (\%)} \\
\midrule
1 & 3  & 10.59 & 60.74$\pm$1.93 & 59.24$\pm$2.00 \\
2 & 6  & 10.60 & 60.68$\pm$1.16 & 59.31$\pm$1.04 \\
3 & 9  & 10.61 & 60.18$\pm$1.90 & 59.12$\pm$1.57 \\
4 & 12 & 10.62 & 59.20$\pm$1.99 & 57.62$\pm$2.16 \\
5 & 15 & 10.63 & 60.47$\pm$0.93 & 59.68$\pm$0.56 \\
\bottomrule
\end{tabular}
\caption{Parameter-controlled shared-projector $K$ sweep (frozen 7B). A single full-vector projector per modality is reused across slots; increasing $K$ mainly changes reader-facing slot count and small position embeddings.}
\label{tab:shared_projector_k}
\end{table}

At $K{=}5$, chunk projection reaches 61.82\% Macro-F1, compared with 60.03\% for the shared projector with slot embeddings, at about 10.6 million projector parameters each. With shared projection, scores vary non-monotonically as slots are added. How the writer constructs the slots matters as well as how many it provides.

\section{Full Bandwidth and Scale Sweeps}
\label{sec:full_bandwidth}

Table~\ref{tab:full_bandwidth_supp} reports performance across slot counts and reader sizes on both datasets.

\begin{table}[htbp]
\centering
\scriptsize
\noindent\textbf{IEMOCAP frozen expansion-only sweep.}\par\smallskip
\resizebox{\linewidth}{!}{
\begin{tabular}{lcccccc}
\toprule
\textbf{Backbone} & \textbf{$K=1$} & \textbf{$K=2$} & \textbf{$K=3$} & \textbf{$K=4$} & \textbf{$K=5$} & \textbf{$K=7$}\\
\midrule
3B & \IemocapTealThreeBFrozenKOneAcc~/~\IemocapTealThreeBFrozenKOneFOne & \IemocapTealThreeBFrozenKTwoAcc~/~\IemocapTealThreeBFrozenKTwoFOne & \IemocapTealThreeBFrozenKThreeAcc~/~\IemocapTealThreeBFrozenKThreeFOne & \IemocapTealThreeBFrozenKFourAcc~/~\IemocapTealThreeBFrozenKFourFOne & \IemocapTealThreeBFrozenKFiveAcc~/~\IemocapTealThreeBFrozenKFiveFOne & \IemocapTealThreeBFrozenKSevenAcc~/~\IemocapTealThreeBFrozenKSevenFOne\\
7B & \IemocapTealSevenBFrozenKOneAcc~/~\IemocapTealSevenBFrozenKOneFOne & \IemocapTealSevenBFrozenKTwoAcc~/~\IemocapTealSevenBFrozenKTwoFOne & \IemocapTealSevenBFrozenKThreeAcc~/~\IemocapTealSevenBFrozenKThreeFOne & \IemocapTealSevenBFrozenKFourAcc~/~\IemocapTealSevenBFrozenKFourFOne & \IemocapTealSevenBFrozenKFiveAcc~/~\IemocapTealSevenBFrozenKFiveFOne & \IemocapTealSevenBFrozenKSevenAcc~/~\IemocapTealSevenBFrozenKSevenFOne\\
30B & \IemocapTealThirtyBFrozenKOneAcc~/~\IemocapTealThirtyBFrozenKOneFOne & \IemocapTealThirtyBFrozenKTwoAcc~/~\IemocapTealThirtyBFrozenKTwoFOne & \IemocapTealThirtyBFrozenKThreeAcc~/~\IemocapTealThirtyBFrozenKThreeFOne & \IemocapTealThirtyBFrozenKFourAcc~/~\IemocapTealThirtyBFrozenKFourFOne & \IemocapTealThirtyBFrozenKFiveAcc~/~\IemocapTealThirtyBFrozenKFiveFOne & \IemocapTealThirtyBFrozenKSevenAcc~/~\IemocapTealThirtyBFrozenKSevenFOne\\
\bottomrule
\end{tabular}}

\medskip
\noindent\textbf{IEMOCAP expansion-plus-LoRA sweep, shared widths.}\par\smallskip
\resizebox{\linewidth}{!}{
\begin{tabular}{lccc}
\toprule
\textbf{Backbone} & \textbf{$K=1$} & \textbf{$K=3$} & \textbf{$K=5$}\\
\midrule
3B & \IemocapTealThreeBKOneExpansionLoraAcc~/~\IemocapTealThreeBKOneExpansionLoraFOne & \IemocapTealThreeBKThreeExpansionLoraAcc~/~\IemocapTealThreeBKThreeExpansionLoraFOne & \IemocapTealThreeBKFiveExpansionLoraAcc~/~\IemocapTealThreeBKFiveExpansionLoraFOne\\
7B & \IemocapTealSevenBKOneExpansionLoraAcc~/~\IemocapTealSevenBKOneExpansionLoraFOne & \IemocapTealSevenBKThreeExpansionLoraAcc~/~\IemocapTealSevenBKThreeExpansionLoraFOne & \IemocapTealSevenBKFiveExpansionLoraAcc~/~\IemocapTealSevenBKFiveExpansionLoraFOne\\
30B & \IemocapTealThirtyBKOneExpansionLoraAcc~/~\IemocapTealThirtyBKOneExpansionLoraFOne & \IemocapTealThirtyBKThreeExpansionLoraAcc~/~\IemocapTealThirtyBKThreeExpansionLoraFOne & \IemocapTealThirtyBKFiveExpansionLoraAcc~/~\IemocapTealThirtyBKFiveExpansionLoraFOne\\
\bottomrule
\end{tabular}}

\medskip
\noindent\textbf{IEMOCAP 30B expansion-plus-LoRA intermediate widths.}\par\smallskip
\resizebox{0.65\linewidth}{!}{
\begin{tabular}{lcc}
\toprule
\textbf{Backbone} & \textbf{$K=2$} & \textbf{$K=4$}\\
\midrule
30B & \IemocapTealThirtyBKTwoExpansionLoraAcc~/~\IemocapTealThirtyBKTwoExpansionLoraFOne & \IemocapTealThirtyBKFourExpansionLoraAcc~/~\IemocapTealThirtyBKFourExpansionLoraFOne\\
\bottomrule
\end{tabular}}

\medskip
\noindent\textbf{CMU-MOSEI across reader sizes.}\par\smallskip
\resizebox{\linewidth}{!}{
\begin{tabular}{lccccc}
\toprule
\textbf{Reader} & \textbf{$K=1$} & \textbf{$K=2$} & \textbf{$K=3$} & \textbf{$K=4$} & \textbf{$K=5$}\\
\midrule
3B frozen & \MoseiTealMoseiThreeBFrozenKOneAccTwo~/~\MoseiTealMoseiThreeBFrozenKOneFOne & \MoseiTealMoseiThreeBFrozenKTwoAccTwo~/~\MoseiTealMoseiThreeBFrozenKTwoFOne & \MoseiTealMoseiThreeBFrozenKThreeAccTwo~/~\MoseiTealMoseiThreeBFrozenKThreeFOne & \MoseiTealMoseiThreeBFrozenKFourAccTwo~/~\MoseiTealMoseiThreeBFrozenKFourFOne & \MoseiTealMoseiThreeBFrozenKFiveAccTwo~/~\MoseiTealMoseiThreeBFrozenKFiveFOne\\
3B LoRA & \MoseiTealMoseiThreeBLoraKOneAccTwo~/~\MoseiTealMoseiThreeBLoraKOneFOne & \MoseiTealMoseiThreeBLoraKTwoAccTwo~/~\MoseiTealMoseiThreeBLoraKTwoFOne & \MoseiTealMoseiThreeBLoraKThreeAccTwo~/~\MoseiTealMoseiThreeBLoraKThreeFOne & \MoseiTealMoseiThreeBLoraKFourAccTwo~/~\MoseiTealMoseiThreeBLoraKFourFOne & \MoseiTealMoseiThreeBLoraKFiveAccTwo~/~\MoseiTealMoseiThreeBLoraKFiveFOne\\
7B frozen & \MoseiTealMoseiSevenBFrozenKOneAccTwo~/~\MoseiTealMoseiSevenBFrozenKOneFOne & \MoseiTealMoseiSevenBFrozenKTwoAccTwo~/~\MoseiTealMoseiSevenBFrozenKTwoFOne & \MoseiTealMoseiSevenBFrozenKThreeAccTwo~/~\MoseiTealMoseiSevenBFrozenKThreeFOne & \MoseiTealMoseiSevenBFrozenKFourAccTwo~/~\MoseiTealMoseiSevenBFrozenKFourFOne & \MoseiTealMoseiSevenBFrozenKFiveAccTwo~/~\MoseiTealMoseiSevenBFrozenKFiveFOne\\
7B LoRA & \MoseiTealMoseiSevenBLoraKOneAccTwo~/~\MoseiTealMoseiSevenBLoraKOneFOne & \MoseiTealMoseiSevenBLoraKTwoAccTwo~/~\MoseiTealMoseiSevenBLoraKTwoFOne & \MoseiTealMoseiSevenBLoraKThreeAccTwo~/~\MoseiTealMoseiSevenBLoraKThreeFOne & \MoseiTealMoseiSevenBLoraKFourAccTwo~/~\MoseiTealMoseiSevenBLoraKFourFOne & \MoseiTealMoseiSevenBLoraKFiveAccTwo~/~\MoseiTealMoseiSevenBLoraKFiveFOne\\
30B frozen & \MoseiTealMoseiThirtyBFrozenKOneAccTwo~/~\MoseiTealMoseiThirtyBFrozenKOneFOne & \MoseiTealMoseiThirtyBFrozenKTwoAccTwo~/~\MoseiTealMoseiThirtyBFrozenKTwoFOne & \MoseiTealMoseiThirtyBFrozenKThreeAccTwo~/~\MoseiTealMoseiThirtyBFrozenKThreeFOne & \MoseiTealMoseiThirtyBFrozenKFourAccTwo~/~\MoseiTealMoseiThirtyBFrozenKFourFOne & \MoseiTealMoseiThirtyBFrozenKFiveAccTwo~/~\MoseiTealMoseiThirtyBFrozenKFiveFOne\\
30B LoRA & \MoseiTealMoseiThirtyBLoraKOneAccTwo~/~\MoseiTealMoseiThirtyBLoraKOneFOne & \MoseiTealMoseiThirtyBLoraKTwoAccTwo~/~\MoseiTealMoseiThirtyBLoraKTwoFOne & \MoseiTealMoseiThirtyBLoraKThreeAccTwo~/~\MoseiTealMoseiThirtyBLoraKThreeFOne & \MoseiTealMoseiThirtyBLoraKFourAccTwo~/~\MoseiTealMoseiThirtyBLoraKFourFOne & \MoseiTealMoseiThirtyBLoraKFiveAccTwo~/~\MoseiTealMoseiThirtyBLoraKFiveFOne\\
\bottomrule
\end{tabular}}
\caption{Full bandwidth and reader-scale sweeps. Cells report Acc./Macro-F1 for IEMOCAP and Acc-2/Macro-F1 for CMU-MOSEI.}
\label{tab:full_bandwidth_supp}
\end{table}

\section{Effective Rank Across Slot Counts}
\label{sec:erank_sweep}

We measure attention rank at $K\!\in\!\{1,3,5,7,11\}$ with a newly initialized, untrained projector for each $K$. This sweep measures the reader's response at initialization; Section~\ref{sec:additional-controls} separately reports token similarity after training.

\begin{table}[htbp]
\centering
\begin{tabular}{lccccc}
\toprule
$K$ ($N{=}3K$) & 1 (3) & 3 (9) & 5 (15) & 7 (21) & 11 (33) \\
\midrule
3B  & 1.96 & 4.71 & 8.00  & 10.79 & 16.44 \\
7B  & 2.28 & 5.51 & 8.51  & 11.52 & 16.73 \\
30B & \textbf{2.67} & \textbf{7.17} & \textbf{11.24} & \textbf{15.23} & \textbf{22.29} \\
\bottomrule
\end{tabular}
\caption{Effective rank of post-softmax attention matrices with untrained projectors, measured on 64 validation samples from fold~0.}
\label{tab:erank_sweep}
\end{table}

Effective rank increases with $K$ at all three scales and is highest for the 30B reader at every measured $K$. At $K{=}11$, it is 22.29, compared with 16.44 and 16.73 for 3B and 7B. The task-level sweeps in Table~\ref{tab:full_bandwidth_supp} show that rank and task scores need not follow the same trend.

\section{Sensitivity of Scale Extrapolation}
\label{sec:extrapolation}

We fit a curve through the three LoRA scaling points $\{(3\text{B}, 62.03\%), (7\text{B}, 62.16\%), (30\text{B}, 65.06\%)\}$ in $\log_{10}(N)$ space as a sensitivity check for the LoRA-only trend relative to the MLP-EMO reference ($65.97\%$).

\begin{table}[htbp]
\centering
\begin{tabular}{lcc}
\toprule
\textbf{Fit} & \textbf{Parity at} & \textbf{RSS} \\
\midrule
Log-linear  & $\approx$68B & 0.63 \\
Log-quadratic & $\approx$39B & $\approx 0$ \\
\bottomrule
\end{tabular}
\caption{Three-point scale extrapolation for the LoRA-only trend relative to MLP-EMO.}
\label{tab:extrapolation}
\end{table}

The quadratic interpolates all three measured points. Estimated parity with MLP-EMO shifts from about 68B to 39B depending on the fit; both estimates extrapolate beyond the largest measured backbone (30B).

\section{Numerical Stability with Missing Modalities}
\label{sec:finite_gradient_missing}

We compare hard-zero masking, learned absence tokens, and training without modality dropout in the 30B reader. The comparison uses IEMOCAP fold~0, batch size~4, and modality dropout of 0.2 in the two masking settings. We monitor the loss and token gradients over the first three batches.

\begin{table}[htbp]
\centering
\begin{tabular}{lccc}
\toprule
\textbf{Input absence} & \textbf{Loss} & \textbf{Token grad} & \textbf{NaN grad}\\
\midrule
Hard zero & finite & non-finite & $24{,}576/98{,}304$\\
No dropout & finite & finite & $0/98{,}304$\\
Learned missing token & finite & finite & $0/98{,}304$\\
\bottomrule
\end{tabular}
\caption{Loss and token gradients on the second training batch for three missing-modality settings.}
\label{tab:missing_stability_supp}
\end{table}

Hard-zero masking yields non-finite token gradients despite a finite loss, while the gradients remain finite with learned absence tokens and without dropout. To compare recognition scores, Table~\ref{tab:missing_semantics_control_supp} holds the frozen 3B backbone, $K=4$, training dropout, and evaluation masks fixed. Learned absence tokens give modest mean gains, with the largest change and greater fold variability when text is masked.

\begin{table}[htbp]
\centering
\scriptsize
\resizebox{\linewidth}{!}{
\begin{tabular}{lcccccccc}
\toprule
\multirow{2}{*}{\textbf{Training absence}} &
\multicolumn{2}{c}{\textbf{All}} &
\multicolumn{2}{c}{\textbf{Mask T}} &
\multicolumn{2}{c}{\textbf{Mask A}} &
\multicolumn{2}{c}{\textbf{Mask V}}\\
\cmidrule(lr){2-3}\cmidrule(lr){4-5}\cmidrule(lr){6-7}\cmidrule(lr){8-9}
& \textbf{Acc.} & \textbf{F1} & \textbf{Acc.} & \textbf{F1} & \textbf{Acc.} & \textbf{F1} & \textbf{Acc.} & \textbf{F1}\\
\midrule
Hard zero & \IemocapMissingSemanticsHardZeroAllAcc & \IemocapMissingSemanticsHardZeroAllFOne & \IemocapMissingSemanticsHardZeroMaskTextAcc & \IemocapMissingSemanticsHardZeroMaskTextFOne & \IemocapMissingSemanticsHardZeroMaskAudioAcc & \IemocapMissingSemanticsHardZeroMaskAudioFOne & \IemocapMissingSemanticsHardZeroMaskVisualAcc & \IemocapMissingSemanticsHardZeroMaskVisualFOne\\
Learned missing token & \IemocapMissingSemanticsLearnedMissingAllAcc & \IemocapMissingSemanticsLearnedMissingAllFOne & \IemocapMissingSemanticsLearnedMissingMaskTextAcc & \IemocapMissingSemanticsLearnedMissingMaskTextFOne & \IemocapMissingSemanticsLearnedMissingMaskAudioAcc & \IemocapMissingSemanticsLearnedMissingMaskAudioFOne & \IemocapMissingSemanticsLearnedMissingMaskVisualAcc & \IemocapMissingSemanticsLearnedMissingMaskVisualFOne\\
\bottomrule
\end{tabular}}
\caption{Matched hard-zero vs. learned-missing performance control on IEMOCAP. Both rows use the 3B frozen \method{} reader with $K=4$, modality dropout $0.2$, and identical evaluation masks. Values are 3-fold mean $\pm$ fold standard deviation.}
\label{tab:missing_semantics_control_supp}
\end{table}

\section{Evidence Structure and Missing-Modality Stress Tests}
\label{sec:evidence_structure_supp}

Tables~\ref{tab:missing_modality_supp} and~\ref{tab:shuffle_control_supp} expand on main-paper Tables~3 and~4, respectively. Both tests change the inputs at evaluation while keeping the trained models fixed.

\begin{table}[htbp]
\centering
\scriptsize
\noindent\textbf{IEMOCAP 3B missing-token \method{} interface.}\par\smallskip
\resizebox{\linewidth}{!}{
\begin{tabular}{lccccccc}
\toprule
\textbf{Metric} & \textbf{All} & \textbf{Mask T} & \textbf{Mask A} & \textbf{Mask V} & \textbf{T only} & \textbf{A only} & \textbf{V only}\\
\midrule
Acc. & $62.36{\pm}1.37$ & $41.28{\pm}3.39$ & $58.42{\pm}1.10$ & $61.51{\pm}1.68$ & $57.98{\pm}0.60$ & $36.57{\pm}4.60$ & $25.59{\pm}0.86$\\
Macro-F1 & $61.46{\pm}1.66$ & $39.70{\pm}2.31$ & $57.12{\pm}0.86$ & $60.19{\pm}1.65$ & $56.27{\pm}0.77$ & $34.27{\pm}3.14$ & $25.11{\pm}2.29$\\
\bottomrule
\end{tabular}}

\medskip
\noindent\textbf{IEMOCAP feature-space and bridge controls, Macro-F1 (mean${\pm}$std).}\par\smallskip
\resizebox{\linewidth}{!}{
\begin{tabular}{lccccccc}
\toprule
\textbf{Reader} & \textbf{All} & \textbf{Mask T} & \textbf{Mask A} & \textbf{Mask V} & \textbf{T only} & \textbf{A only} & \textbf{V only}\\
\midrule
MLP & $64.89{\pm}1.04$ & $44.25{\pm}2.13$ & $59.51{\pm}1.62$ & $63.13{\pm}1.13$ & $57.51{\pm}1.17$ & $38.09{\pm}3.01$ & $26.72{\pm}2.38$\\
3-token Transformer & $63.04{\pm}1.54$ & $42.86{\pm}2.04$ & $57.01{\pm}1.22$ & $61.57{\pm}1.58$ & $55.81{\pm}1.31$ & $37.46{\pm}1.98$ & $28.46{\pm}1.80$\\
Learned-query bridge & $62.59{\pm}1.49$ & $42.39{\pm}1.51$ & $57.60{\pm}1.05$ & $61.30{\pm}1.48$ & $55.82{\pm}1.31$ & $37.78{\pm}1.47$ & $28.11{\pm}1.70$\\
\bottomrule
\end{tabular}}

\medskip
\noindent\textbf{CMU-MOSEI feature-space, bridge, and token controls, Macro-F1 (mean${\pm}$std).}\par\smallskip
\resizebox{\linewidth}{!}{
\begin{tabular}{lccccccc}
\toprule
\textbf{Reader} & \textbf{All} & \textbf{Mask T} & \textbf{Mask A} & \textbf{Mask V} & \textbf{T only} & \textbf{A only} & \textbf{V only}\\
\midrule
MLP & \MoseiMissingMlpAllFOne & \MoseiMissingMlpMaskTextFOne & \MoseiMissingMlpMaskAudioFOne & \MoseiMissingMlpMaskVisualFOne & \MoseiMissingMlpTextOnlyFOne & \MoseiMissingMlpAudioOnlyFOne & \MoseiMissingMlpVisualOnlyFOne\\
3-token Transformer & \MoseiMissingThreeTokenTransformerAllFOne & \MoseiMissingThreeTokenTransformerMaskTextFOne & \MoseiMissingThreeTokenTransformerMaskAudioFOne & \MoseiMissingThreeTokenTransformerMaskVisualFOne & \MoseiMissingThreeTokenTransformerTextOnlyFOne & \MoseiMissingThreeTokenTransformerAudioOnlyFOne & \MoseiMissingThreeTokenTransformerVisualOnlyFOne\\
Learned-query bridge & \MoseiMissingLearnedQueryBridgeAllFOne & \MoseiMissingLearnedQueryBridgeMaskTextFOne & \MoseiMissingLearnedQueryBridgeMaskAudioFOne & \MoseiMissingLearnedQueryBridgeMaskVisualFOne & \MoseiMissingLearnedQueryBridgeTextOnlyFOne & \MoseiMissingLearnedQueryBridgeAudioOnlyFOne & \MoseiMissingLearnedQueryBridgeVisualOnlyFOne\\
\method{} 3B LoRA $K=3$ & \MoseiMissingTealMoseiThreeBLoraKThreeAllFOne & \MoseiMissingTealMoseiThreeBLoraKThreeMaskTextFOne & \MoseiMissingTealMoseiThreeBLoraKThreeMaskAudioFOne & \MoseiMissingTealMoseiThreeBLoraKThreeMaskVisualFOne & \MoseiMissingTealMoseiThreeBLoraKThreeTextOnlyFOne & \MoseiMissingTealMoseiThreeBLoraKThreeAudioOnlyFOne & \MoseiMissingTealMoseiThreeBLoraKThreeVisualOnlyFOne\\
\bottomrule
\end{tabular}}
\caption{Missing-modality stress tests. The main-paper table reports point estimates only; this table gives the corresponding mean${\pm}$std records. ``Mask'' removes one modality at evaluation, while ``only'' keeps one modality. IEMOCAP 3B panel reports Accuracy and Macro-F1; the other panels report Macro-F1.}
\label{tab:missing_modality_supp}
\end{table}

\begin{table}[htbp]
\centering
\scriptsize
\noindent\textbf{IEMOCAP validation shuffle.}\par\smallskip
\begin{tabular}{lcc}
\toprule
\textbf{Validation input} & \textbf{Acc.} & \textbf{Macro-F1}\\
\midrule
Aligned features & \IemocapFeatureShuffleMlpAllAcc & \IemocapFeatureShuffleMlpAllFOne\\
Shuffle text & \IemocapFeatureShuffleMlpShuffleTextAcc & \IemocapFeatureShuffleMlpShuffleTextFOne\\
Shuffle audio & \IemocapFeatureShuffleMlpShuffleAudioAcc & \IemocapFeatureShuffleMlpShuffleAudioFOne\\
Shuffle visual & \IemocapFeatureShuffleMlpShuffleVisualAcc & \IemocapFeatureShuffleMlpShuffleVisualFOne\\
Shuffle each modality & \IemocapFeatureShuffleMlpShuffleEachAcc & \IemocapFeatureShuffleMlpShuffleEachFOne\\
\bottomrule
\end{tabular}

\medskip
\noindent\textbf{CMU-MOSEI test shuffle.}\par\smallskip
\resizebox{\linewidth}{!}{
\begin{tabular}{lcccc}
\toprule
\textbf{Test input} & \textbf{MAE} & \textbf{Corr.} & \textbf{Acc-2} & \textbf{Macro-F1}\\
\midrule
Aligned features & \MoseiFeatureShuffleMoseiMlpAllMae & \MoseiFeatureShuffleMoseiMlpAllCorr & \MoseiFeatureShuffleMoseiMlpAllAccTwo & \MoseiFeatureShuffleMoseiMlpAllFOne\\
Shuffle text & \MoseiFeatureShuffleMoseiMlpShuffleTextMae & \MoseiFeatureShuffleMoseiMlpShuffleTextCorr & \MoseiFeatureShuffleMoseiMlpShuffleTextAccTwo & \MoseiFeatureShuffleMoseiMlpShuffleTextFOne\\
Shuffle audio & \MoseiFeatureShuffleMoseiMlpShuffleAudioMae & \MoseiFeatureShuffleMoseiMlpShuffleAudioCorr & \MoseiFeatureShuffleMoseiMlpShuffleAudioAccTwo & \MoseiFeatureShuffleMoseiMlpShuffleAudioFOne\\
Shuffle visual & \MoseiFeatureShuffleMoseiMlpShuffleVisualMae & \MoseiFeatureShuffleMoseiMlpShuffleVisualCorr & \MoseiFeatureShuffleMoseiMlpShuffleVisualAccTwo & \MoseiFeatureShuffleMoseiMlpShuffleVisualFOne\\
Shuffle each modality & \MoseiFeatureShuffleMoseiMlpShuffleEachMae & \MoseiFeatureShuffleMoseiMlpShuffleEachCorr & \MoseiFeatureShuffleMoseiMlpShuffleEachAccTwo & \MoseiFeatureShuffleMoseiMlpShuffleEachFOne\\
\bottomrule
\end{tabular}}
\caption{Feature-shuffle controls. The trained MLP reader is fixed and one test/validation modality is permuted across examples. IEMOCAP reports Acc / Macro-F1; CMU-MOSEI reports MAE, Corr., Acc-2, and Macro-F1.}
\label{tab:shuffle_control_supp}
\end{table}

\section{Evaluation Protocol and Paired Comparisons}
\label{sec:protocol_checks}

\begin{table}[htbp]
\centering
\small
\begin{tabular}{@{}L{0.22\linewidth}L{0.25\linewidth}L{0.45\linewidth}@{}}
\toprule
\textbf{Question} & \textbf{Check} & \textbf{Observation} \\
\midrule
Data partitions & Dialog and sample disjointness & IEMOCAP folds are dialog-disjoint; CMU-MOSEI train/validation/test partitions are sample-disjoint; normalization uses training statistics only. \\
MLP stability & MLP-EMO 5 seeds $\times$ 3 folds & $65.97{\pm}1.59$ Acc. and $64.76{\pm}1.31$ Macro-F1; seed-mean Acc. std. is $0.28$. \\
IEMOCAP paired comparison & MLP-EMO vs. 30B native-RMS $K=4$ & McNemar $p{=}3.92{\times}10^{-8}$; bootstrap MLP-minus-token Acc. CI $[2.02,4.18]$. \\
IEMOCAP evidence location & Shuffle text/audio/visual in MLP reader & Acc. changes to $32.21{\pm}3.34$, $50.49{\pm}1.28$, and $63.20{\pm}1.37$. \\
CMU-MOSEI evidence location & Shuffle text/audio/visual in MLP reader & Acc-2 changes to $54.96{\pm}0.54$, $80.26{\pm}0.72$, and $79.76{\pm}0.66$. \\
\bottomrule
\end{tabular}
\caption{Data partitions, variability, and paired comparisons for the fixed-feature experiments.}
\label{tab:protocol_checks}
\end{table}

\section{Additional Reader Comparisons}
\label{sec:additional-controls}

The audio-training and adapter comparisons use separate IEMOCAP training, selection, and evaluation partitions of 64, 16, and 40 dialogs per fold, respectively. CMU-MOSEI uses its standard train, validation, and test splits. Scores are means and standard deviations across three IEMOCAP folds or three CMU-MOSEI seeds.

\subsection{Training on Audio}

Two MLPs with 128 hidden units are trained either on audio alone or on all modalities with modality dropout of 0.2. When evaluated on audio alone, the audio-trained reader gains 4.41 Macro-F1 points on IEMOCAP and 4.32 on CMU-MOSEI.

\begin{table}[htbp]
\centering
\begin{tabular}{lcc}
\toprule
Dataset & Audio-only training & All-modality training \\
\midrule
IEMOCAP & $41.87\pm1.60$ & $37.46\pm2.29$ \\
CMU-MOSEI & $51.17\pm0.61$ & $46.85\pm2.13$ \\
\bottomrule
\end{tabular}
\caption{Macro-F1 (\%) when both MLPs receive only audio at evaluation.}
\end{table}

\subsection{Token Count and Input Adapters}

Both datasets use the text backbone of Qwen3-Omni-30B-A3B-Instruct with query/value LoRA, interleaved modality tokens, mean pooling, and an MLP with 512 hidden units. IEMOCAP uses a six-class output with cross-entropy; CMU-MOSEI uses a scalar output with $L_1$ loss. The runs share a cap of 50 epochs with patience~15.

The chunk and query adapters use the same backbone, readout, and training budget, with trainable parameter counts differing by less than 3\%. At $K=5$, the repeated-token setting averages tokens within each modality, matches the original overall RMS, and repeats the averaged tokens. It preserves token count, modality order, and trainable parameter count.

\begin{table}[htbp]
\centering
\begin{tabular}{lccc}
\toprule
Adapter & $K$ & IEMOCAP Macro-F1 (\%) & CMU-MOSEI MAE \\
\midrule
Chunk & 1 & $60.04\pm0.78$ & $0.6300\pm0.0011$ \\
Chunk & 3 & $60.61\pm0.62$ & $0.6406\pm0.0056$ \\
Chunk & 5 & $61.07\pm1.12$ & $0.6391\pm0.0044$ \\
Query & 5 & $59.94\pm2.09$ & $0.6259\pm0.0015$ \\
Repeated tokens & 5 & $60.32\pm2.15$ & $0.6270\pm0.0065$ \\
\bottomrule
\end{tabular}
\caption{Comparisons with the same backbone and readout.}
\end{table}

At $K=5$ on IEMOCAP, chunk projection exceeds repetition by 0.76 mean Macro-F1 points (paired dialog bootstrap 95\% interval: $[-0.66, 2.10]$). On CMU-MOSEI, the query adapter and repetition both yield lower mean MAE than chunk projection. We measure mean pairwise cosine similarity between the input tokens of the trained $K=5$ chunk adapters on 64 fixed validation samples per run. It is 0.3196 on IEMOCAP and 0.3392 on CMU-MOSEI.

\subsection{Classification Heads}

We compare three head settings with a frozen 3B backbone, $K=4$, and no RMS calibration. The settings use the same backbone, token count, and base training settings, and vary the heads used in the loss and prediction. Macro-F1 across three IEMOCAP folds is $60.49\pm0.62$ for the MLP alone, $59.66\pm0.52$ for the semantic head alone, and $58.83\pm3.13$ for both heads together, in percent.

\subsection{Training Cost}
\label{sec:training-cost}

The IEMOCAP 30B chunk reader with $K=5$ and LoRA trains 10,477,062 parameters, including 3,342,336 in the query and value adapters. On two 40~GB A100s with batch size~32, increasing $K$ from 1 to 5 changes median step time from 0.663~s to 0.679~s and maximum per-GPU peak allocated memory from 29.36 to 30.34~GiB. We measure ten steps after three warm-up steps.

\par\medskip\noindent\begin{minipage}{\linewidth}
\subsection{Reader Sizes}
\makeatletter\def\@captype{table}\makeatother
\setlength{\abovecaptionskip}{5pt}
\setlength{\belowcaptionskip}{0pt}
\renewcommand{\arraystretch}{0.94}
\centering
\begin{tabular}{lr}
\toprule
\textbf{Reader / setting} & \textbf{Scale} \\
\midrule
MLP-EMO (5 seeds $\times$ 3 folds) & 0.95M \\
3-token Transformer, depth 2 & 2.34M \\
3-token Transformer, depth 6 & 5.50M \\
Late fusion & 0.76M \\
LLaVA TEAL$_{K=4}$ + RMS & 6.61B \\
LLaVA TEAL$_{K=4}$ + RMS + LoRA & 6.61B \\
Llama-3.2-Vision$_{K=1}$ + RMS & 10.6B \\
Llama-3.2-Vision TEAL$_{K=4}$ + RMS & 10.6B \\
\bottomrule
\end{tabular}
\caption{Reader sizes for the IEMOCAP configurations in Table~2 of the main paper.}
\end{minipage}\par

\clearpage
\bibliographystyle{plainnat}
\bibliography{supplement-references}